\documentclass[10pt,letterpaper,twocolumn]{tx}
\usepackage[T1]{fontenc}
\usepackage{newtxtext,newtxmath}
\usepackage{xcolor,xspace,needspace,placeins,makecell}
\usepackage{booktabs,multirow,colortbl,tabularx}
\usepackage{algorithm,algorithmic}
\usepackage{caption}

\usepackage{overpic} 
\usepackage{pgfplots}
\usepgfplotslibrary{groupplots}
\usetikzlibrary{calc}
\pgfplotsset{compat=1.18}
\newcommand{\scisfigurefamily}{\fontfamily{qtm}\selectfont}
\newcommand{\scisfigurefont}{\scisfigurefamily\fontsize{8pt}{9pt}\selectfont}

\newcommand{\scisfigtext}[2]{%
  \normalfont\scisfigurefamily\fontsize{#1}{#1}\selectfont #2%
}
\newcommand{\scisfiglabel}[5][c]{%
  \put(#2,#3){\makebox(0,0)[#1]{\scisfigtext{#4pt}{#5}}}%
}

\definecolor{metablue}{HTML}{0866FF}    
\definecolor{metaorange}{HTML}{E8710A}  
\definecolor{metagray}{HTML}{8C8C8C}    
\definecolor{metagreen}{HTML}{1E8E3E}   

\hypersetup{
  colorlinks=true,
  allcolors=metablue
}

\newcommand{\dearsuccess}[2]{\ensuremath{#1}\,{\color{black!50}\ensuremath{\pm #2}}}
\newcommand{\method}{ROAT\xspace}

\newcommand{\hexec}{H_{\text{exec}}}              
\newcommand{\nkeep}{k}                            

\newcommand{\imgobs}{I}                           
\newcommand{\stateobs}{s}                         
\newcommand{\lang}{\ell}                          
\newcommand{\obs}{O}                              
\newcommand{\mA}{\mathbf{A}}                      
\newcommand{\mAbar}{\bar{\mathbf{A}}}             
\newcommand{\mF}{\mathbf{F}}                      

\newcommand{\vb}{\mathbf{b}}                      
\newcommand{\vbhat}{\hat{\mathbf{b}}}             
\newcommand{\vq}{\mathbf{q}}                      

\newcommand{\vy}{\mathbf{y}}                      
\newcommand{\vyhat}{\hat{\mathbf{y}}}             

\newcommand{\Kset}{\mathcal{K}}                   

\newcommand{\dec}{D}                              
\newcommand{\obsenc}{f_\eta}                      
\newcommand{\ptheta}{p_\theta}                    
\newcommand{\actnorm}{\mathcal{N}}                

\usepackage{microtype,balance,stfloats,eso-pic}
\titleformat*{\section}{\large\sffamily\bfseries}
\titleformat*{\subsection}{\normalsize\sffamily\bfseries}
\titleformat*{\subsubsection}{\normalsize\sffamily\bfseries}
\titlespacing*{\subsubsection}{0pt}{0.55em}{0.05em}
\hypersetup{
  pdftitle={Residual Ordered Action Tokenization},
  pdfauthor={Kai Zhao, Zhixing Yang, Qihua Wu, Yaying Lei, Pudu He, Haoran Jiang, Enquan Yang, Wubang Yuan, DengPing Fan, Dan Zeng}
}

\AddToShipoutPictureBG*{\AtPageUpperLeft{%
  \put(\LenToUnit{\dimexpr1in+\hoffset+\oddsidemargin\relax},-15){%
    \makebox(0,0)[tl]{\includegraphics[height=1.2cm,trim=32.12bp 0bp 32.12bp 0bp,clip]{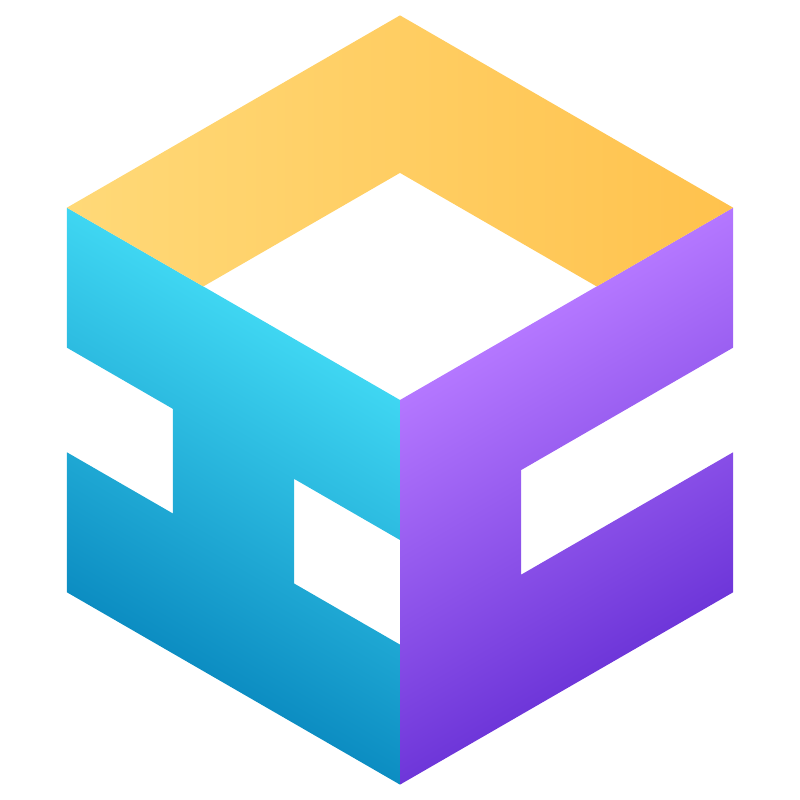}}}%
  \put(\LenToUnit{\dimexpr1in+\hoffset+\oddsidemargin+\textwidth\relax},-21){%
    \makebox(0,0)[tr]{\includegraphics[height=0.8cm]{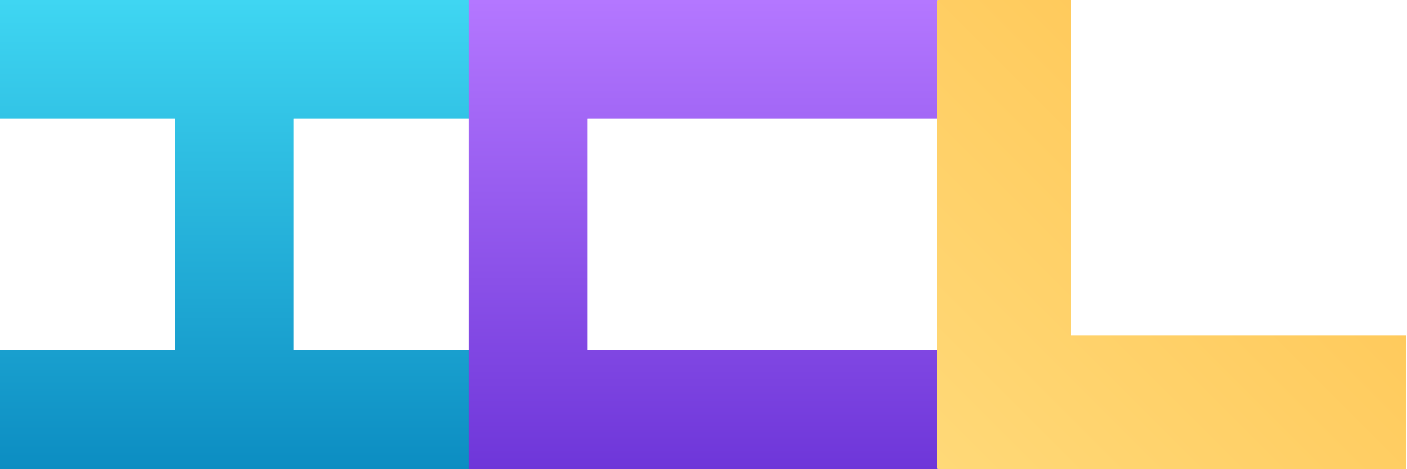}}}%
}}

\title{Residual Ordered Action Tokenization}
\author{
    Kai Zhao\orcid{0000-0002-2496-0829}\textsuperscript{1},
    Zhixing Yang\textsuperscript{1},
    Qihua Wu\textsuperscript{1},
    Yaying Lei\textsuperscript{1},
    Pudu He\textsuperscript{1},\\
    Haoran Jiang\textsuperscript{1},
    Enquan Yang\textsuperscript{1},
    Wubang Yuan\textsuperscript{1},
    Deng-Ping Fan\orcid{0000-0002-5245-7518}\textsuperscript{2},
    Dan Zeng\textsuperscript{1}
}
\affiliation{
    \textsuperscript{1}Shanghai University, Shanghai, China \quad
    \textsuperscript{2}Nankai University, Tianjin, China
}
\email{
    \url{https://github.com/intcomp/roat}
}
\begin{abstract}
Action tokenization is essential for autoregressive policies in
vision-language-action (VLA) models, serving as the critical interface between
continuous control and discrete token sequences in robotic learning.
Existing action tokenizers typically require generating the full sequence before
decoding, sacrificing decoding flexibility.
Ordered approaches such as Ordered Action Tokenization (OAT) address this by enabling progressive decoding and anytime inference.
However, OAT relies on a single stage of finite scalar quantization,
which inevitably loses fine action details.
Simply expanding the vocabulary to compensate increases prediction difficulty and degrades policy performance.
To overcome this limitation, we propose Residual Ordered Action Tokenization
(ROAT), which enhances ordered action representations through residual
refinement without enlarging the vocabulary.
It combines Affine Residual Quantization to recover lost action details with Interleaved Pair Modeling to preserve anytime prefix decoding.
Together, these designs substantially improve action reconstruction fidelity
while retaining flexible autoregressive generation.
Extensive experiments across four simulation benchmarks and two physical
manipulation tasks show that ROAT achieves lower reconstruction error and
outperforms existing baselines in task success rates,
improving average simulation success by 9.5 percentage points over OAT.
Moreover, these gains come with negligible parameter and computational overhead.
\end{abstract}
\begin{document}
\raggedbottom
\maketitle
\section{Introduction}
\label{sec:intro}

Vision-language-action (VLA) models~\cite{rt22023arxiv,openvla,black2024pi0vla} offer a promising approach to robot learning by connecting visual perception and language understanding with the generation of robot control actions.
Among mainstream VLA paradigms,
autoregressive VLA~\cite{rt22023arxiv,openvla,fast} remains a widely adopted formulation because it directly aligns action generation with the next-token prediction objective of pretrained vision-language backbones~\cite{driess2023palme}.
In this paradigm,
action tokenizers~\cite{fast} serve as a critical interface between continuous actions and discrete token sequences.
These discrete tokens provide the target representations that the VLA policy learns to predict.
The performance of autoregressive VLAs therefore depends strongly on the quality of the representations produced by the action tokenizer~\cite{fast}.
A key challenge is to design an action tokenizer that produces discrete tokens amenable to accurate autoregressive prediction while preserving the information needed for high-fidelity reconstruction of continuous actions~\cite{oat}.

\begin{figure*}[t]
\centering
\input{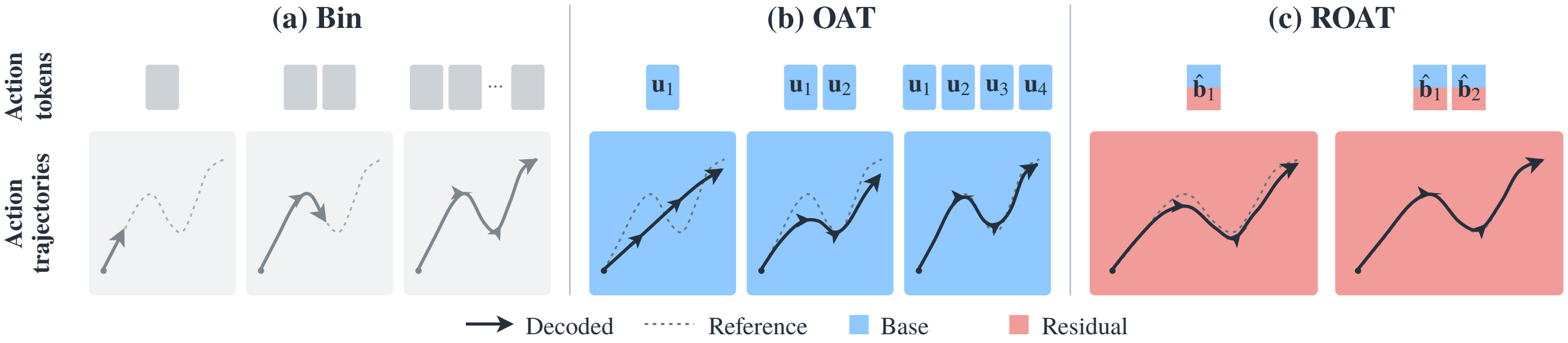}
\caption{\textbf{Schematic comparison of trajectory reconstruction.}
(a) Bin decodes sequentially by timestep;
(b) OAT decodes full trajectories from base codes $\mathbf{u}_i$;
(c) ROAT pairs base and residual codes into $\hat{\mathbf{b}}_i$,
recovering fine trajectory details with fewer tokens.}
\label{fig:motivation}
\end{figure*}

A common action tokenization method in autoregressive VLAs is per-dimension
binning~\cite{rt22023arxiv,openvla},
which independently discretizes each action component at every timestep.
Although straightforward, this approach does not capture the correlations across
timesteps and action dimensions~\cite{fast}.
Consequently, it produces long token sequences~\cite{fast} that require numerous
autoregressive prediction steps and must be generated in full~\cite{oat} to
complete an action trajectory, as shown in Figure~\ref{fig:motivation}(a).
To improve representation efficiency,
recent studies have explored more compact action tokenization strategies,
including frequency-domain transforms~\cite{fast},
spline representations~\cite{zhou2025beast},
and learned vector quantization~\cite{vqvla,liu2026faster}.
These methods compress continuous action chunks into shorter discrete token
sequences,
reducing the number of autoregressive prediction steps.
However, many compact tokenizers~\cite{fast,zhou2025beast,vqvla,liu2026faster}
still rely on decoding the full sequence.
Under this design,
the policy must generate all tokens before decoding an action chunk.
This limits the flexibility of autoregressive action generation when different token budgets are desired.

In this context,
Ordered Action Tokenization (OAT)~\cite{oat} introduces an ordered action representation that progressively reconstructs action information from token prefixes.
By encouraging earlier latent positions to capture more essential information,
OAT enables full action chunks to be progressively reconstructed from token
prefixes of varying lengths, as shown in Figure~\ref{fig:motivation}(b).
Such prefix decoding provides a flexible trade-off between token sequence length and reconstruction fidelity.
However,
OAT encodes each latent position with a single finite scalar quantization
(FSQ)~\cite{fsq} code from a discrete vocabulary~\cite{oat},
incurring quantization error that discards fine action details.
As shown in prior OAT analysis~\cite{oat},
simply enlarging the vocabulary to reduce this error inflates the policy output
head and complicates autoregressive prediction,
ultimately degrading downstream task performance.
Therefore, increasing representational capacity without expanding the vocabulary
remains an open challenge.

A direct way to overcome this representational bottleneck is to reuse the quantization error~\cite{rqvae,parker2025scaling}.
Encoding a continuous latent vector $\mathbf{b}$ with a single base FSQ code
$\mathbf{u}$ from a fixed vocabulary $\mathcal{V}$ of size
$V = \vert{}\mathcal{V}\vert{}$ leaves an unencoded residual
$\mathbf{r} = \mathbf{b} - \mathbf{u}$,
causing information loss by discarding fine action details.
A second quantization stage can map $\mathbf{r}$ to a residual token over $\mathcal{V}$ to obtain a correction vector $\mathbf{c}$.
Adding $\mathbf{c}$ to $\mathbf{u}$ yields a refined representation $\hat{\mathbf{b}} = \mathbf{u} + \mathbf{c}$.
Both $\mathbf{u}$ and $\mathbf{c}$ come from the shared vocabulary,
expanding the representational space at each position from $V$ to up to $V^2$
distinct vectors while keeping the policy output head unchanged.
However, realizing this idea directly faces two challenges.
First, a grid mismatch arises because raw residuals span a narrower range than
base latents, which leads to code collapse onto the central level of the shared
grid and leaves most quantization levels underutilized.
Second, generating two tokens per position in a stagewise order results in
prefix incompatibility, where early truncation separates base tokens from their
corresponding residual codes and leaves later refined positions as incomplete
pairs.

To address these challenges,
this work proposes Residual Ordered Action Tokenization (ROAT).
To resolve the shared-grid mismatch,
ROAT employs \textbf{Affine Residual Quantization}.
It applies a learnable affine transformation to align raw residuals with the shared grid before quantization.
This calibration enables effective use of the discrete levels without a separate residual encoder.
To maintain prefix compatibility,
ROAT adopts \textbf{Interleaved Pair Modeling} across tokenizer pretraining and policy learning.
It masks prefixes over complete token pairs during pretraining and interleaves base and residual tokens during policy learning.
This design keeps refined pairs intact for prefix decoding and allows later predictions to condition on earlier corrections.
Together, these two components reduce quantization error under a fixed
vocabulary while preserving flexible anytime decoding,
enabling finer trajectory reconstruction at every prefix budget compared to OAT,
as illustrated in Figure~\ref{fig:motivation}(c).

We evaluate ROAT on four simulation benchmarks, including LIBERO, RoboMimic,
MetaWorld, and MimicGen.
Experimental results demonstrate that it consistently achieves lower action reconstruction errors and higher closed-loop task success rates than OAT across all evaluated latent position counts.
With eight latent positions,
the proposed framework improves average success rates by 9.5 percentage points across the four benchmarks.
The main contributions of this work are summarized as follows:
\begin{itemize}
  \item We propose a residual ordered action tokenization framework named ROAT to overcome the representational limit of ordered action tokenizers under a fixed vocabulary while preserving flexible anytime decoding.
  \item We design Affine Residual Quantization and Interleaved Pair Modeling to resolve shared-grid mismatch and prefix incompatibility.
  Affine Residual Quantization aligns narrow residuals to the shared FSQ grid via a learnable affine transformation.
  Interleaved Pair Modeling combines complete-position prefix masking with interleaved token serialization to keep refined pairs intact and allow later base predictions to condition on earlier corrections.
  \item Extensive experiments demonstrate that ROAT consistently outperforms OAT in closed-loop task success rates across four simulation benchmarks and remains effective on two physical manipulation tasks.
\end{itemize}

\section{Related Work}
\label{sec:related}
\paragraph{Action representations for robot policies.}
Autoregressive policies often represent robot actions as discrete tokens within
unified multimodal streams, allowing direct integration with vision language
backbones as in Gato~\cite{reed2022gato}, VIMA~\cite{jiang2022vima},
RT-1~\cite{rt1}, RT-2~\cite{rt22023arxiv}, and OpenVLA~\cite{openvla},
while Open X-Embodiment~\cite{openx2023} studies pooling cross embodiment data
for generalist policy learning.
Other imitation learning studies improve generalization across sim-to-real domain shifts~\cite{zhou2026domain}
or mitigate discriminator overfitting in high-dimensional adversarial imitation~\cite{han2026expose}.
An alternative paradigm predicts continuous action
chunks~\cite{zhao2023actpolicy,zhang2025actionchunkingexploratorydata} through
iterative generative models: Diffusion Policy~\cite{diffusionpolicy} adapts
diffusion to visuomotor control alongside diffusion
planning~\cite{janner2022diffuser}, DP3~\cite{ze2024dp3} incorporates point
cloud observations for spatial precision,
and Consistency Policy~\cite{prasad2024consistency} accelerates sampling.
More recently, Octo~\cite{octo2023} adopts a diffusion action head,
whereas $\pi_0$~\cite{black2024pi0vla} and
$\pi_{0.5}$~\cite{intelligence2025pi05vla} employ flow matching for high
frequency continuous control.
Beyond supervised demonstration cloning, reinforcement learning methods advance embodied control~\cite{ji2026evolving}
via causal action empowerment~\cite{cao2025causal} and joint active vision and action learning for manipulation~\cite{wang2025activevision}.
Orthogonal to action representation, execution level methods such as
UMI~\cite{chi2024umi} and Real-Time Chunking~\cite{black2025rtc} address system
latency and smooth transitions between consecutive chunks,
while smoothed tube-based MPC mitigates optimization delays in dexterous manipulation~\cite{luo2024mpc}.
ROAT instead focuses on the discrete token sequence predicted before an action chunk is decoded.

\paragraph{Compact action tokens.}
Independent per dimension binning scales sequence length linearly with both
action horizon and dimensionality,
creating heavy autoregressive inference overhead.
To obtain compact representations, FAST~\cite{fast} compresses discrete cosine
coefficients with byte pair encoding~\cite{gage1994bpe},
while BEAST~\cite{zhou2025beast} parameterizes trajectories using spline control
points.
Related trajectory-level skill formulations also parameterize motion primitives with fuzzy systems~\cite{zeng2025trajectory}.
Learned tokenizers offer another route: Behavior
Transformers~\cite{shafiullah2022bet} pair discrete clusters with continuous
offsets, VQ-BeT~\cite{vqbet} adopts vector quantization~\cite{oord2017vq} to
learn discrete latent actions,
and QueST~\cite{quest} quantizes learned skill latents with FSQ~\cite{fsq}.
Beyond direct action compression, discrete latent actions also provide effective
supervision during video pretraining in LAPA~\cite{ye2024lapa} and enable
parallel iterative decoding with revision in Masked Generative
Policy~\cite{zhuang2026mgp}.
However, most of these tokenizers still require generating the entire sequence
before decoding.
In contrast, we focus on sequential autoregressive generation where any prefix
must suffice to decode a complete action chunk.

\paragraph{Ordered tokens and prefix decoding.}
Progressive image compression~\cite{toderici2016progressive,johnston2017adaptive} demonstrates how incremental bits can steadily refine an existing reconstruction.
To induce ordered representations in neural networks,
nested dropout~\cite{ripple2014learnorderedreprwithnesteddropout} truncates
latent vectors during training, while Matryoshka
learning~\cite{kusupati2022matryoshkareprlearning} optimizes embeddings across
multiple prefix lengths.
In visual generation, TiTok~\cite{yu2024imageworth32tok} compresses images into
compact latent sequences, FlexTok~\cite{bachmann2025flextok} trains decoders on
variable token prefixes, VAR~\cite{var} orders predictions by spatial scale,
and Wen et al.~\cite{wen2025principalcomponentsenablenew} analyze how successive
visual tokens capture complementary information.
In multimodal vision-language settings, TokenCom~\cite{jiang2026tokencom} similarly fuses dual-resolution visual tokens into compact sequences.
In robotics, OAT~\cite{oat} combines nested dropout with causal attention over
encoder registers~\cite{darcet2024vitneedsregisters}.
Unlike ordering transform coefficients before compression~\cite{fast},
training directly on discrete prefixes teaches the decoder to reconstruct a full
action chunk even when the policy stops early under tight inference budgets.
However, a single FSQ code per position forces a tradeoff between precision and
vocabulary size~\cite{oat};
ROAT retains this positional ordering while using a coupled base-residual pair
at each position to recover fine details without expanding the vocabulary.

\paragraph{Residual quantization of actions.}
Product quantization~\cite{jegou2011product} partitions a vector into
independent subspaces, whereas additive quantization~\cite{babenko2014additive}
represents it as a sum of multiple codes.
In learned visual tokenizers, VQ-VAE-2~\cite{razavi2019vqvae2} separates
information across spatial resolutions, residual quantization~\cite{rqvae}
refines individual image latents, and discrete bottleneck design similarly
shapes sequence modeling in MAGVIT~\cite{yu2022magvit} and its
successor~\cite{yu2023magvit2}.
In audio coding, SoundStream~\cite{soundstream}, EnCodec~\cite{encodec},
and DAC~\cite{kumar2023dac} apply successive residual stages to progressively
improve reconstruction fidelity.
Within robotics, VQ-BeT~\cite{vqbet} and VQ-VLA~\cite{vqvla} employ residual
vector quantization, while FASTer~\cite{liu2026faster} organizes policy
predictions into structured blocks.
Residual FSQ has also been explored for speech coding~\cite{parker2025scaling}.
However, applying residual quantization~\cite{rqvae} directly to ordered FSQ
latents~\cite{oat} underutilizes the shared grid on narrow residuals and breaks
prefix decoding if base and residual tokens are separated across stages.
ROAT resolves both issues via an affine calibration before the second FSQ stage
and interleaved base-residual pairs trained jointly on position prefixes,
allowing each position to be refined without altering the decoded horizon.


\begin{figure*}[t]
\centering
\input{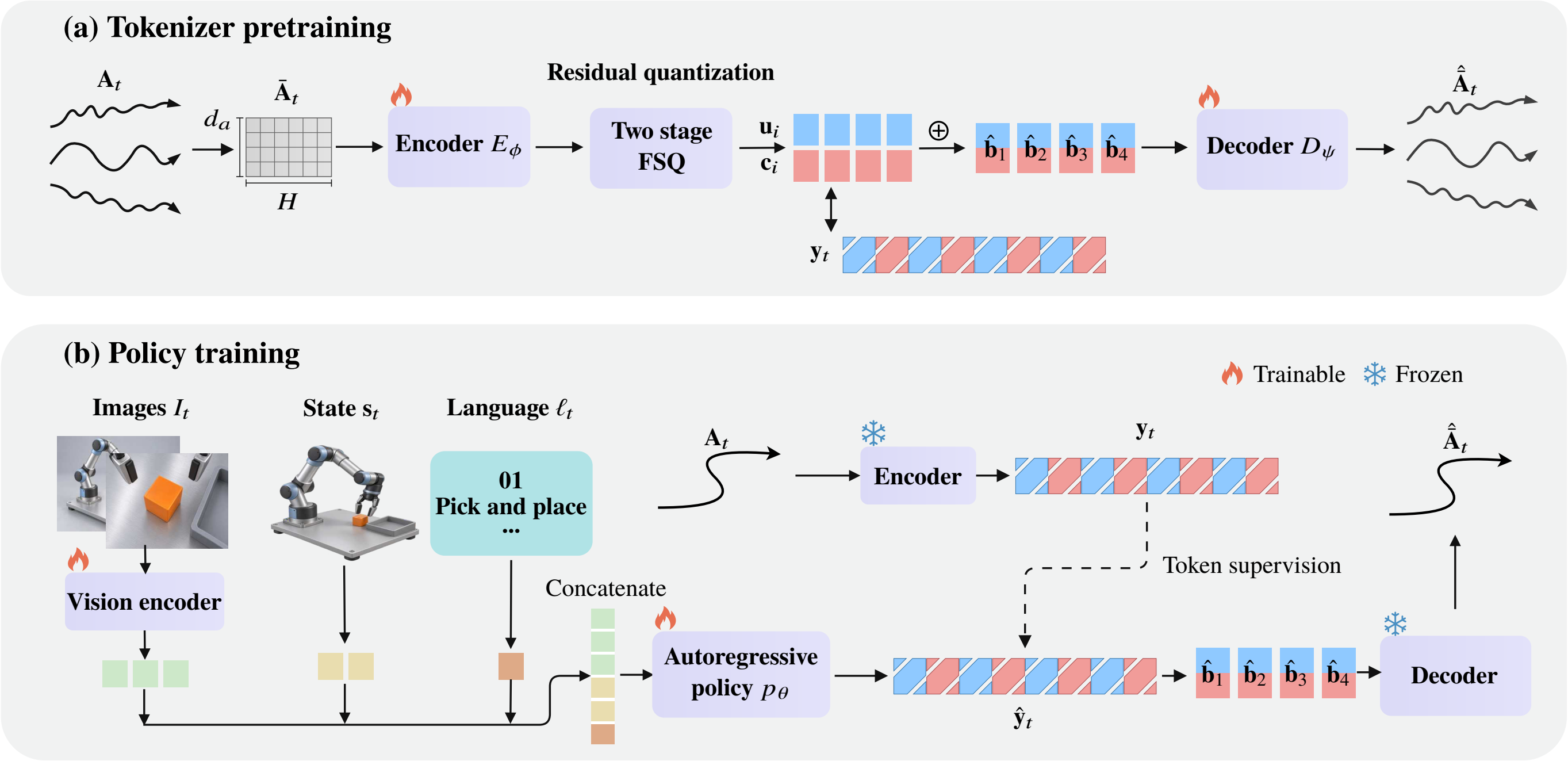}
\caption{\textbf{Two-stage training of ROAT.}
(a) During tokenizer pretraining, each base vector $\mathbf{u}_i$ is refined by
an additive residual correction $\mathbf{c}_i$ to form $\hat{\mathbf{b}}_i$,
and prefixes of the refined latents are decoded to reconstruct normalized
actions $\hat{\bar{\mathbf{A}}}_t$.
(b) During policy training, the frozen tokenizer supplies interleaved target
tokens $\mathbf{y}_t$ to supervise policy predictions $\hat{\mathbf{y}}_t$
conditioned on observations.
Blue and coral denote base and residual components,
solid columns show continuous vectors, and striped cells show discrete tokens.}
\label{fig:framework}
\end{figure*}

\section{Method}
\label{sec:method}

This section presents the ROAT framework in detail.
First, Section~\ref{sec:prelim} introduces the problem formulation and the
background on ordered action tokenization.
Next, Section~\ref{sec:rfsq} and Section~\ref{sec:prefix} explain the two core
components,
namely Affine Residual Quantization and Interleaved Pair Modeling.
Finally, Section~\ref{sec:policy} details the tokenizer pretraining,
autoregressive policy learning,
and anytime execution.

\subsection{Preliminaries and Core Challenges}
\label{sec:prelim}

\paragraph{Problem formulation.}
We consider vision-language-action (VLA) learning from demonstrations
$\mathcal{D} = \{(O_t, \mathbf{A}_t)\}$,
aiming to learn a policy $\pi_\theta(\mathbf{A}_t \mid O_t)$ that maps an observation $O_t$ to an action chunk $\mathbf{A}_t = [\mathbf{a}_t, \dots, \mathbf{a}_{t+H-1}] \in \mathbb{R}^{H \times d_a}$.
Here, each observation $O_t = (I_t, \mathbf{s}_t, \ell_t)$ consists of input
images $I_t$, robot state $\mathbf{s}_t$,
and language $\ell_t$, while $H$ and $d_a$ denote the prediction horizon and
action dimension, respectively.

Specifically, we formulate the policy as an autoregressive model that generates
discrete tokens conditioned on $O_t$.
To map each continuous action chunk into a compact discrete sequence and
reconstruct it,
we employ an action tokenizer comprising an encoder $E_\phi$,
a quantization module, and a decoder $D_\psi$.
Given a normalized action chunk
$\bar{\mathbf{A}}_t = \mathcal{N}(\mathbf{A}_t)$,
we follow OAT~\cite{oat} and equip $E_\phi$ with $K$ learnable registers under causal attention to extract an ordered sequence of latent vectors:
\begin{equation}
\mathbf{B} = E_\phi(\bar{\mathbf{A}}_t) = [\mathbf{b}_1, \dots, \mathbf{b}_K]^\top \in \mathbb{R}^{K \times d_b},
\label{eq:ordered}
\end{equation}
where $\mathbf{b}_i \in \mathbb{R}^{d_b}$ denotes the continuous latent vector at position $i$.
The quantization module maps each $\mathbf{b}_i$ to a discrete representation
$\hat{\mathbf{b}}_i$,
forming
$\hat{\mathbf{B}} = [\hat{\mathbf{b}}_1, \dots, \hat{\mathbf{b}}_K]^\top$,
from which the decoder reconstructs the normalized action chunk:
\begin{equation}
\hat{\bar{\mathbf{A}}}_t = D_\psi(\hat{\mathbf{B}}).
\label{eq:tokenizer-decoding}
\end{equation}

\begin{figure*}[t]
\centering
\begin{minipage}{\textwidth}
\input{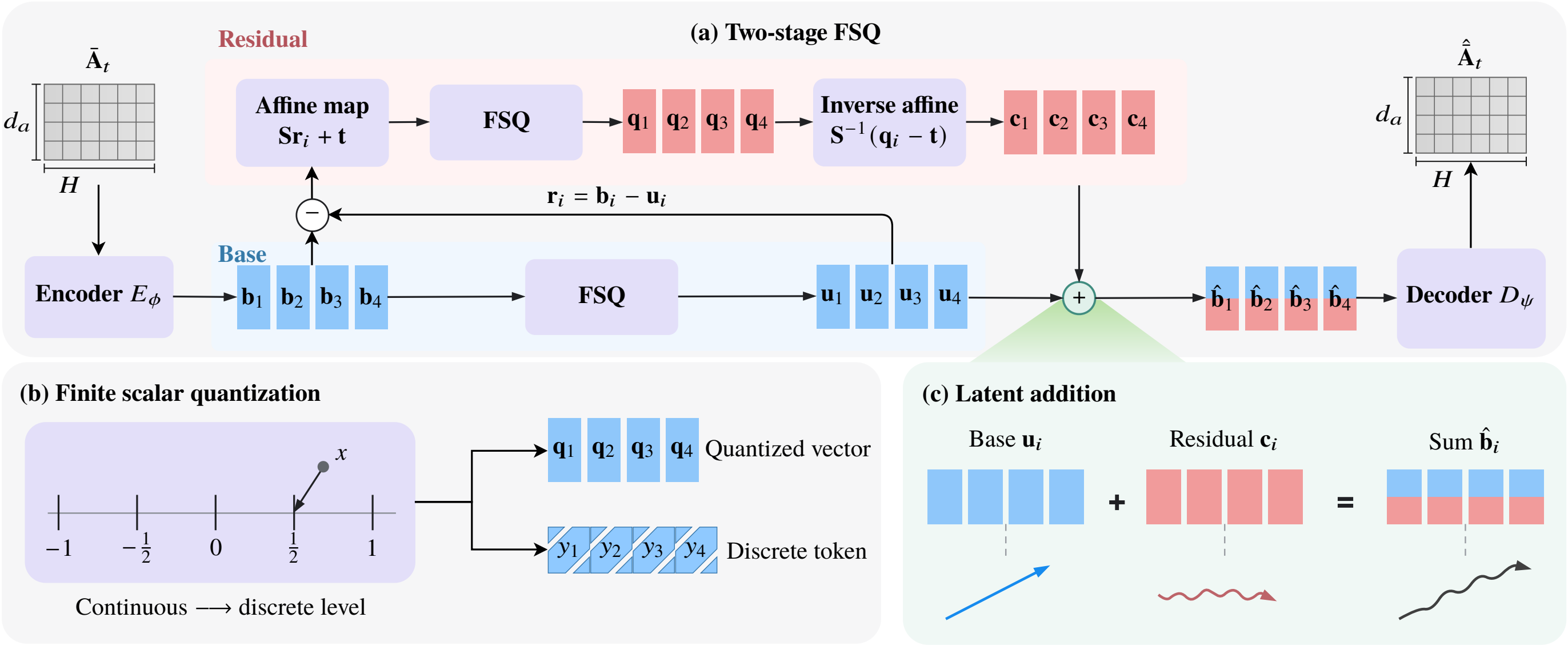}
\end{minipage}
\caption{\textbf{Affine Residual Quantization.}
(a) Each latent $\mathbf{b}_i$ is quantized to a base vector
$\mathbf{u}_i \in \mathcal{V}$, while its residual
$\mathbf{r}_i = \mathbf{b}_i - \mathbf{u}_i$ is calibrated by
$(\mathbf{S}, \mathbf{t})$, quantized to $\mathbf{q}_i \in \mathcal{V}$,
and mapped back to $\mathbf{c}_i$ via the inverse transform.
(b) FSQ rounds each bounded scalar to a discrete level,
pairing each quantized vector $\mathbf{u}_i$ with a discrete token $y_i$.
(c) Adding $\mathbf{u}_i$ and $\mathbf{c}_i$ yields the refined latent $\hat{\mathbf{b}}_i = \mathbf{u}_i + \mathbf{c}_i$.}
\label{fig:tokenizer}
\end{figure*}

\paragraph{Finite scalar quantization.}
 Finite scalar quantization (FSQ)~\cite{fsq} discretizes a continuous vector
 $\mathbf{b} \in \mathbb{R}^{d_b}$ by quantizing each dimension independently,
 as illustrated in Figure~\ref{fig:tokenizer}(b).
 Defining $L_j$ uniformly spaced quantization levels along each dimension $j$ yields an implicit vocabulary $\mathcal{V}$ of size $V = \prod_{j=1}^{d_b} L_j$.
 A bounding function $f$ maps each component of $\mathbf{b}$ into its
 quantization range,
 and a rounding operator $l$ assigns it to the nearest discrete level:
\begin{equation}
\mathbf{q} = Q(\mathbf{b}) = l(f(\mathbf{b})) \in \mathcal{V}.
\label{eq:fsq}
\end{equation}
Each grid point in $\mathcal{V}$ corresponds to a unique discrete token $y \in \{0, \dots, V-1\}$.
We denote the resulting quantized vector and discrete token jointly as $\mathrm{FSQ}(\mathbf{b}) = (\mathbf{q}, y)$.

\paragraph{Single-code bottleneck and residual design challenges.}
 Representing each ordered latent $\mathbf{b}_i$ with a single FSQ code
 constrains $\hat{\mathbf{b}}_i$ to at most $V$ discrete points,
 inevitably leaving an unencoded quantization error $\mathbf{r}_i = \mathbf{b}_i - Q(\mathbf{b}_i)$.
 Directly enlarging $V$ to reduce this error is undesirable because it expands the policy's output classification head and increases per-token prediction complexity.
 Refining each latent position with a second quantized code over the same
 vocabulary $\mathcal{V}$ avoids inflating the output layer,
 yet it introduces two practical challenges.

First,
directly applying the shared FSQ grid to the residual $\mathbf{r}_i$ causes a grid mismatch because $\mathbf{r}_i$ spans a narrower range than the original latent $\mathbf{b}_i$.
As a result, most discrete levels remain underutilized and the resulting
corrections become negligible.
Second,
assigning two tokens to each position complicates ordered prefix decoding.
Truncating the sequence can separate a base token from its residual correction.
Therefore, decoder prefix masking and autoregressive token serialization require
careful coordination.
Such coordination enables early termination to produce valid and refined action chunks.

\subsection{Affine Residual Quantization}
\label{sec:rfsq}
Figure~\ref{fig:framework} summarizes the ROAT training pipeline.
To resolve both the capacity limit of a single code and the grid mismatch
problem,
ROAT refines each ordered latent vector through two quantization stages coupled
by a learnable affine calibration,
as shown in Figure~\ref{fig:tokenizer}(a).
At latent position $i$,
the first FSQ stage quantizes the continuous encoder latent $\mathbf{b}_i$ into
a base vector $\mathbf{u}_i \in \mathcal{V}$ and a base token $y_i^{(u)}$,
exposing the uncaptured quantization residual $\mathbf{r}_i$ as

\begin{equation}
(\mathbf{u}_i, y_i^{(u)}) = \mathrm{FSQ}(\mathbf{b}_i), \quad \mathbf{u}_i \in \mathcal{V}, \quad \mathbf{r}_i = \mathbf{b}_i - \mathbf{u}_i.
\label{eq:base}
\end{equation}

Feeding $\mathbf{r}_i$ directly into the shared quantizer causes small residuals to collapse onto a few central grid levels.
To avoid this collapse without training a separate residual encoder,
ROAT aligns the residual distribution with the shared grid $\mathcal{V}$ through a learnable affine transformation.
Specifically,
let $\mathbf{S} \in \mathbb{R}^{d_b \times d_b}$ denote a diagonal scaling matrix with strictly positive diagonal entries and let $\mathbf{t} \in \mathbb{R}^{d_b}$ denote a shift vector.
The residual is first mapped into a calibrated space as $\mathbf{z}_i$ and quantized by the shared FSQ module into a vector $\mathbf{q}_i \in \mathcal{V}$ and a residual token $y_i^{(c)}$.
The exact inverse affine map then projects $\mathbf{q}_i$ back to the original latent space to obtain the correction vector $\mathbf{c}_i$.
Formally, these steps are expressed as

\begin{equation}
\begin{aligned}
\mathbf{z}_i &= \mathbf{S} \mathbf{r}_i + \mathbf{t},\\
(\mathbf{q}_i, y_i^{(c)}) &= \mathrm{FSQ}(\mathbf{z}_i), \quad \mathbf{q}_i \in \mathcal{V},\\
\mathbf{c}_i &= \mathbf{S}^{-1}(\mathbf{q}_i - \mathbf{t}).
\end{aligned}
\label{eq:residual}
\end{equation}

After inverse projection,
$\mathbf{S}$ adapts the residual quantization step size along each dimension while $\mathbf{t}$ centers the grid on the residual distribution.
Because $(\mathbf{S}, \mathbf{t})$ introduces only $2d_b$ scalar parameters,
this calibration incurs negligible computational overhead and allows the second stage to utilize the discrete levels of $\mathcal{V}$ effectively.
Adding the correction $\mathbf{c}_i$ to the base vector $\mathbf{u}_i$ yields the refined latent vector in Figure~\ref{fig:tokenizer}(c) as

\begin{equation}
\hat{\mathbf{b}}_i = \mathbf{u}_i + \mathbf{c}_i.
\label{eq:refined}
\end{equation}

The refined latent $\hat{\mathbf{b}}_i$ is passed to the decoder $D_\psi$ for
action reconstruction,
while the paired base and residual tokens $(y_i^{(u)}, y_i^{(c)})$ serve as the supervision target for autoregressive policy training at position $i$.

\begin{figure*}[t]
\centering
\input{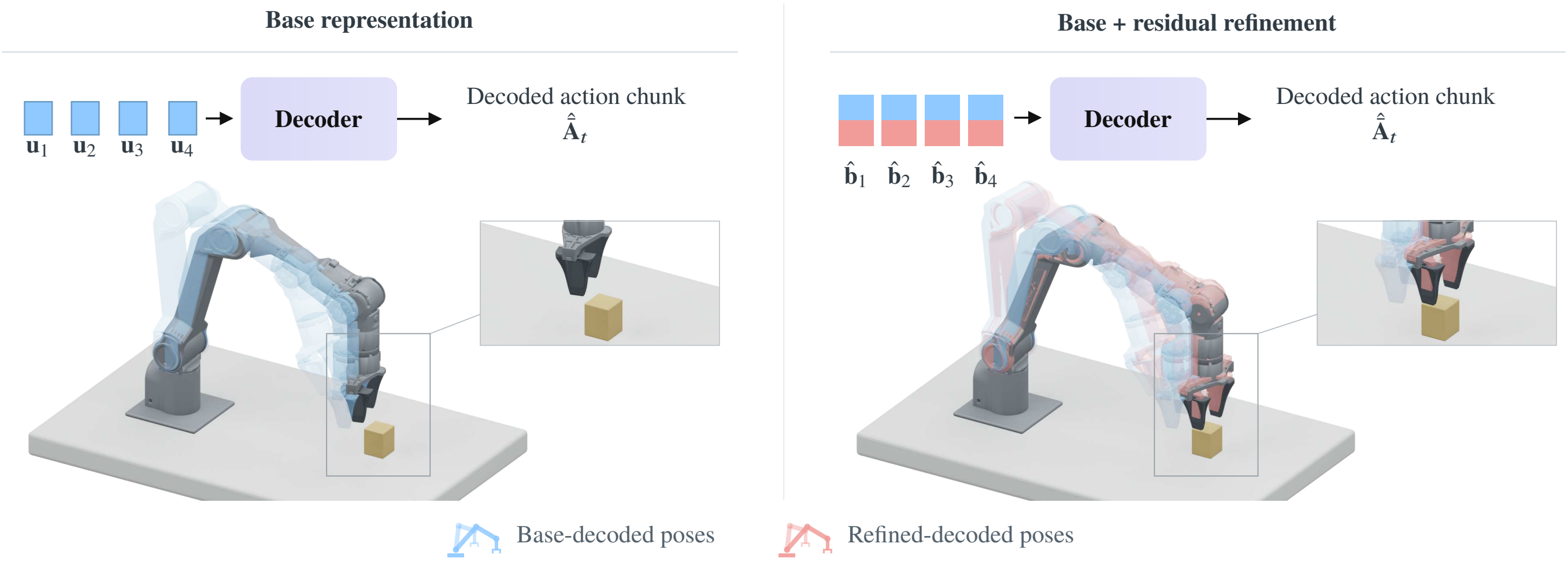}
\caption{\textbf{Conceptual illustration of action decoding with and without residual refinement.}
Decoding from four base vectors $\mathbf{u}_i$ (left) is compared against decoding from refined latents $\hat{\mathbf{b}}_i = \mathbf{u}_i + \mathbf{c}_i$ formed by paired base and residual codes (right).
Blue and coral denote base and residual components,
and the overlaid arm poses and magnified gripper views illustrate the decoded
chunks conceptually rather than as measured reconstructions.}
\label{fig:within_position}
\end{figure*}

As illustrated in Figure~\ref{fig:within_position},
supplying refined latents $\hat{\mathbf{b}}_i$ rather than base vectors $\mathbf{u}_i$ gives the decoder a richer representation without changing the number of latent positions.
This gain arises because pairing two codes expands the capacity at each position from $V$ to up to $V^2$ vectors under the same vocabulary.
Although additional residual stages could expand this capacity further,
each extra stage increases the autoregressive token budget and yields smaller reductions in reconstruction error.
Consistent with the ablation results in Section~\ref{sec:stage_count},
ROAT therefore adopts two quantization stages.

\subsection{Interleaved Pair Modeling}
\label{sec:prefix}
Adding a second code per position addresses latent expressiveness,
but requires preserving the core property of ordered tokenization:
reconstructing a complete action chunk from any valid prefix.
ROAT enforces this property by treating each token pair $(y_i^{(u)}, y_i^{(c)})$ as an indivisible ordered unit across both tokenizer decoding and autoregressive policy generation.

\paragraph{Prefix masking over refined positions.}
As shown in Figure~\ref{fig:framework}(a),
during tokenizer training we apply prefix masking to complete latent positions,
so that the base and residual codes at each position are always kept or masked together.
Specifically, for each training sample,
a prefix length $k$ is sampled uniformly from a prescribed set of supported
budgets $\mathcal{K}$ (e.g.,
$\mathcal{K} = \{1, 2, 4, 8\}$).
Given the refined latents $[\hat{\mathbf{b}}_1, \dots, \hat{\mathbf{b}}_K]$,
we retain positions $i \leqslant k$ and mask out all subsequent positions $i > k$ before passing them to the decoder $D_\psi$.
Crucially, $k$ restricts only the latent prefix visible to the decoder,
not the decoded action horizon.
Regardless of $k$, $D_\psi$ is always trained to reconstruct the full normalized
action chunk $\bar{\mathbf{A}}_t$.
This teaches the decoder to produce coherent coarse-to-fine action chunks as additional refined positions are provided.

\paragraph{Interleaved token serialization.}
To match the prefix masking used during tokenizer training,
we serialize the $K$ token pairs of an action chunk $\mathbf{A}_t$ in position
order,
placing each residual token immediately after its corresponding base token:
\begin{equation}
\mathbf{y}_t = \left[y_{t,1}^{(u)},\, y_{t,1}^{(c)},\, \dots,\, y_{t,K}^{(u)},\, y_{t,K}^{(c)}\right].
\label{eq:serialize}
\end{equation}
Compared with a stagewise ordering that predicts all base tokens
$[y_{t,1}^{(u)}, \dots, y_{t,K}^{(u)}]$ before any residual tokens
$[y_{t,1}^{(c)}, \dots,\allowbreak y_{t,K}^{(c)}]$,
interleaved serialization offers two structural advantages: First,
it ensures prefix compatibility for anytime decoding.
Stopping generation after $2k$ tokens for any $k \in \mathcal{K}$ yields the first $k$ complete token pairs and recovers the refined latents $\hat{\mathbf{b}}_1, \dots, \hat{\mathbf{b}}_k$.
This output matches the prefix structure used during decoder training.
Under stagewise ordering, however,
early termination leaves base tokens without their corresponding residuals and creates a mismatch with decoder training.
Second, it enables later predictions to condition on earlier refinements.
Because an autoregressive policy bases each prediction on all preceding tokens,
placing $y_{t,i}^{(c)}$ immediately after $y_{t,i}^{(u)}$ allows subsequent base predictions $y_{t,j}^{(u)}$ for $j > i$ to leverage the refined representations of earlier positions.
By contrast, stagewise ordering defers all residual tokens until the entire base
sequence has been generated.
Earlier corrections therefore cannot inform later positions.

\subsection{Two-Stage Training and Anytime Execution}
\label{sec:policy}
As illustrated in Figure~\ref{fig:framework},
ROAT builds on \textbf{Affine Residual Quantization} and \textbf{Interleaved Pair Modeling} to train the tokenizer and autoregressive policy sequentially while supporting flexible prefix budgets at deployment.

\paragraph{Stage 1: Tokenizer pretraining.}
Under prefix masking,
the tokenizer minimizes the mean squared error (MSE) between the decoded chunk $\hat{\bar{\mathbf{A}}}_t$ and the full normalized action chunk $\bar{\mathbf{A}}_t$:
\begin{equation}
\mathcal{L}_{\text{tok}} = \text{MSE}(\hat{\bar{\mathbf{A}}}_t, \bar{\mathbf{A}}_t).
\label{eq:reconstruction}
\end{equation}
The encoder $E_\phi$, affine calibration parameters $(\mathbf{S}, \mathbf{t})$,
and decoder $D_\psi$ are jointly optimized using the straight-through estimator (STE) to propagate gradients through both FSQ stages.

\paragraph{Stage 2: Autoregressive policy training.}
After pretraining,
we freeze the tokenizer and use it to convert each demonstration chunk $\mathbf{A}_t$ into its interleaved target sequence $\mathbf{y}_t$ of length $2K$ via Eq.~\eqref{eq:serialize}.
An observation encoder $f_\eta$ extracts conditioning features
$\mathbf{F}_t = f_\eta(O_t)$,
and the autoregressive policy $p_\theta$ is trained over the full sequence by minimizing the negative log-likelihood on the demonstration dataset $\mathcal{D}$:
\begin{equation}
\mathcal{L}_{\text{policy}} = -\mathbb{E}_{\mathcal{D}} \left[ \sum_{n=1}^{2K} \log p_\theta(y_{t,n} \mid y_{t,<n}, \mathbf{F}_t) \right],
\label{eq:policy_loss}
\end{equation}
where $y_{t,n}$ is the token at index $n$ in $\mathbf{y}_t$ and $y_{t,<n}$ denotes all preceding tokens.
Only $f_\eta$ and $p_\theta$ are updated during this stage.

\paragraph{Anytime inference.}
 At deployment, given the current observation $O_t$ and a chosen prefix budget
 $k \in \mathcal{K}$,
 the policy starts from $\langle\text{bos}\rangle$ and autoregressively
 generates $2k$ tokens in interleaved order,
 yielding $k$ complete token pairs $(\hat{y}_{t,i}^{(u)}, \hat{y}_{t,i}^{(c)})_{i=1}^k$.
 Let $g : \{0, \dots, V-1\} \to \mathcal{V}$ map each discrete token index to its corresponding quantized vector in $\mathcal{V}$.
 Each refined latent is recovered via the inverse affine transform:
\begin{equation}
\hat{\mathbf{b}}_{t,i} = g(\hat{y}_{t,i}^{(u)}) + \mathbf{S}^{-1}\!\left(g(\hat{y}_{t,i}^{(c)}) - \mathbf{t}\right), \quad i = 1, \dots, k.
\label{eq:decode}
\end{equation}
\begin{algorithm}[!t]
\caption{\method Policy Execution}
\label{alg:policy}
\footnotesize
\begin{algorithmic}[1]
\REQUIRE Observation $\obs_t$; policy $\ptheta$; frozen decoder $\dec_\psi$; retained position count $\nkeep\in\Kset$
\STATE $\mF_t\gets\obsenc(\obs_t)$;\; $\vyhat_t\gets[\langle\mathrm{bos}\rangle]$
\FOR{$n=1,\ldots,2\nkeep$}
    \STATE Sample $\hat y_{t,n}\sim\ptheta(\cdot\mid\vyhat_t,\mF_t)$ and append it to $\vyhat_t$
\ENDFOR
\STATE Remove $\langle\mathrm{bos}\rangle$ from $\vyhat_t$
\STATE Split $\vyhat_t$ into base tokens at odd positions and residual tokens at even positions
\STATE Recover $\vbhat_{t,i}$ for $i=1,\ldots,\nkeep$ using Eq.~\eqref{eq:decode}
\STATE Mask positions $i>\nkeep$; decode with $\dec_\psi$ to obtain $\hat{\mAbar}_t$
\STATE $\mA_t^{\mathrm{exec}}\gets\actnorm^{-1}(\hat{\mAbar}_t)$
\STATE Execute the first $\hexec$ actions, observe, and replan
\end{algorithmic}
\end{algorithm}

With positions $i > k$ masked,
the frozen decoder $D_\psi$ reconstructs the full normalized action chunk
$\hat{\bar{\mathbf{A}}}_t$,
which is mapped back to executable robot commands via $\mathbf{A}_t^{\text{exec}} = \mathcal{N}^{-1}(\hat{\bar{\mathbf{A}}}_t)$.
The robot then executes the first $H_{\text{exec}} \in \{1, \dots, H\}$ actions
before updating its observation and replanning,
as summarized in Algorithm~\ref{alg:policy}.

\begin{figure*}[t]
\centering
\input{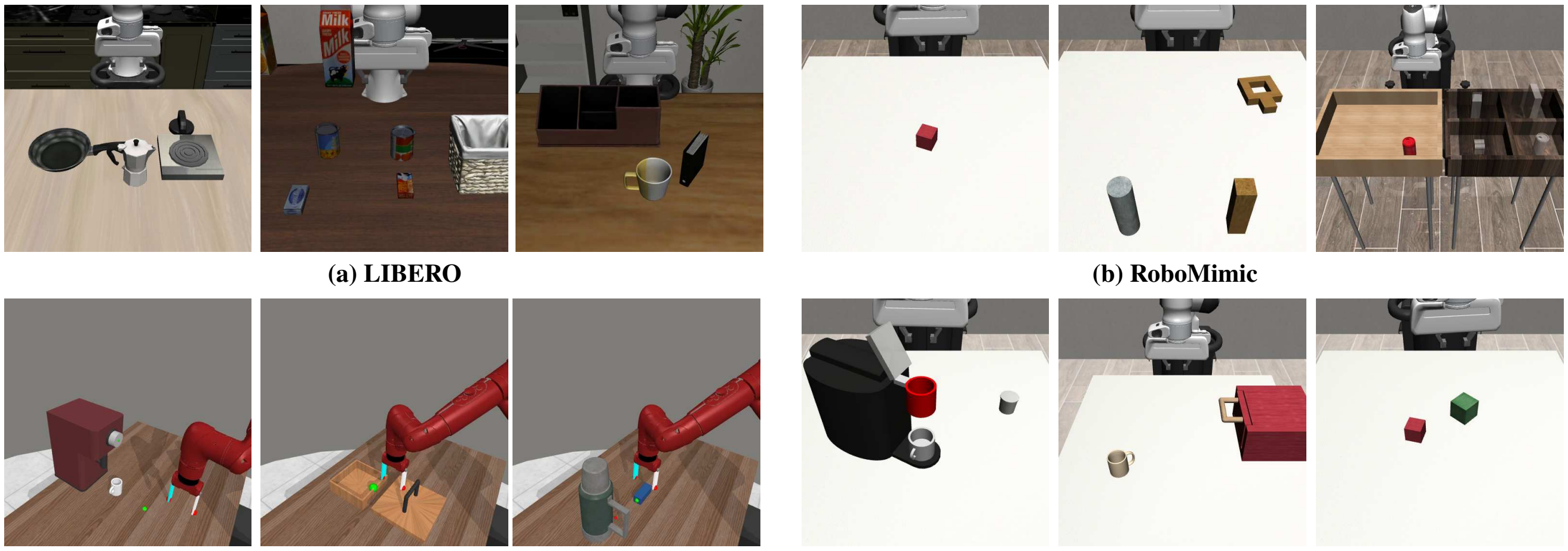}
\caption{\textbf{Simulation benchmarks.}
LIBERO, RoboMimic, MetaWorld, and MimicGen cover varied manipulation tasks and
action dimensions for evaluating ROAT across different control settings.}
\label{fig:simulation_setups}
\end{figure*}

\section{Experiments}
\label{sec:experiments}
We evaluate ROAT on four simulation benchmarks and two manipulation tasks on a physical robot.
Following the experimental setup in Section~\ref{sec:setup},
we first compare closed-loop task success across benchmarks in Section~\ref{sec:performance}.
We then present analysis experiments in Section~\ref{sec:analysis_experiments}
covering action reconstruction fidelity,
matched token budgets and reconstruction cost,
and the number of quantization stages.
Next, Section~\ref{sec:ablations} reports ablation studies on Affine Residual
Quantization and Interleaved Pair Modeling.
Finally,
Section~\ref{sec:simulation_real_analysis} examines residual refinement at the latent and decoded action levels in simulation and validates the approach on a physical robot.

\subsection{Experimental Setup}
\label{sec:setup}

\paragraph{Data Sources.}
We evaluate ROAT on four simulation benchmarks spanning different action
dimensions and demonstration sources,
as shown in Figure~\ref{fig:simulation_setups}.
For LIBERO~\cite{libero},
we use 500 human demonstration trajectories from the LIBERO-10 suite for long-horizon manipulation.
For RoboMimic~\cite{robomimic}, we use 900 trajectories from the Multi-Human
(MH) datasets for Lift, Can, and Square.
For MetaWorld~\cite{metaworld},
we use 200 trajectories collected by scripted expert policies for box-close,
coffee-pull, disassemble, and stick-pull.
For MimicGen~\cite{mimicgen}, we use 600 trajectories from stack\_d0,
coffee\_d0,
and mug\_cleanup\_d0 in the official Core dataset,
which are generated in simulation from a small set of human demonstrations.
Actions are four-dimensional in MetaWorld and seven-dimensional in the other three benchmarks.
Visual observations consist of RGB images at a resolution of $128 \times 128$,
captured from external and wrist cameras in LIBERO, MimicGen, and RoboMimic,
and from four camera views in MetaWorld.
Robot states and task IDs are also provided as policy inputs,
with distinct IDs assigned to different tasks within a scene.
In our experiments,
the task condition $\ell_t$ labeled as Language in Figure~\ref{fig:framework} is represented by a task ID.

\begin{table*}[t]
\centering\footnotesize
\caption{\textbf{Closed-loop success rates in percent on four simulation benchmarks.}
Values are means $\pm$ standard errors over five seeds with 50 episodes per task per seed.
$k$ denotes the number of decoded latent positions.
OAT-$k$ decodes $k$ tokens,
and ROAT-$k$ decodes $k$ paired base and residual tokens.
Dashes indicate that $k$ is not applicable,
and bold marks the highest mean for each benchmark.}
\label{tab:simulation}
\setlength{\tabcolsep}{10pt}
\renewcommand{\arraystretch}{1.14}
\begin{tabular}{@{}lcrrrr@{}}
\toprule
Method & $k$ & LIBERO & RoboMimic & MetaWorld & MimicGen\\
\midrule
Bin & -- & \dearsuccess{12.6}{0.6} & \dearsuccess{33.5}{1.0} & \dearsuccess{37.9}{0.8} & \dearsuccess{3.6}{0.6}\\
FAST & -- & \dearsuccess{25.2}{0.4} & \dearsuccess{20.9}{1.2} & \dearsuccess{14.7}{0.8} & \dearsuccess{13.7}{1.2}\\
QueST & 8 & \dearsuccess{49.7}{1.2} & \dearsuccess{65.2}{1.5} & \dearsuccess{37.8}{0.4} & \dearsuccess{15.2}{1.5}\\
\midrule
OAT-1 & 1 & \dearsuccess{17.1}{0.8} & \dearsuccess{39.9}{1.3} & \dearsuccess{21.6}{0.9} & \dearsuccess{6.0}{0.9}\\
OAT-2 & 2 & \dearsuccess{43.0}{0.5} & \dearsuccess{41.2}{0.5} & \dearsuccess{35.4}{1.3} & \dearsuccess{12.7}{1.2}\\
OAT-4 & 4 & \dearsuccess{47.9}{0.3} & \dearsuccess{58.7}{1.0} & \dearsuccess{36.4}{1.5} & \dearsuccess{20.3}{1.1}\\
OAT-8 & 8 & \dearsuccess{55.2}{0.5} & \dearsuccess{64.4}{1.8} & \dearsuccess{39.7}{1.7} & \dearsuccess{31.9}{1.2}\\
\midrule
ROAT-1 & 1 & \dearsuccess{40.7}{0.8} & \dearsuccess{49.6}{0.4} & \dearsuccess{38.5}{1.0} & \dearsuccess{10.7}{0.6}\\
ROAT-2 & 2 & \dearsuccess{44.1}{0.9} & \dearsuccess{63.3}{1.2} & \dearsuccess{39.8}{1.3} & \dearsuccess{16.7}{0.8}\\
ROAT-4 & 4 & \dearsuccess{51.8}{0.8} & \dearsuccess{66.1}{1.9} & \dearsuccess{40.6}{0.6} & \dearsuccess{29.7}{1.2}\\
ROAT-8 & 8 & \dearsuccess{\mathbf{65.0}}{0.3} & \dearsuccess{\mathbf{70.4}}{0.7} & \dearsuccess{\mathbf{43.7}}{1.1} & \dearsuccess{\mathbf{50.1}}{1.4}\\
\bottomrule
\end{tabular}
\end{table*}

\paragraph{Implementation Details.}
Each ROAT tokenizer uses eight latent positions and FSQ levels $[8, 5, 5, 5]$,
yielding a shared vocabulary $\mathcal{V}$ of size $V=1000$.
For residual affine calibration,
we exponentiate the learned parameters and clamp the resulting diagonal entries of $\mathbf{S}^{-1}$ to $[10^{-4}, 100]$ to maintain strict positivity and numerical stability.
We initialize the affine transformation to the identity map with $\mathbf{S} = \mathbf{I}_{d_b}$ and $\mathbf{t} = \mathbf{0}$.
Following OAT~\cite{oat},
the policy is a Transformer with an embedding dimension of 256, four layers,
and four attention heads, conditioned on images, robot states, and task IDs.
We compare ROAT against Bin~\cite{rt22023arxiv,openvla}, FAST~\cite{fast},
QueST~\cite{quest}, and OAT~\cite{oat}.
In Table~\ref{tab:simulation},
the suffix $k$ denotes the number of latent positions used for decoding.
For the prefix evaluations, OAT and ROAT each use a frozen tokenizer with $K=8$
latent positions and decode the first $k\in\{1,2,4,8\}$ positions at inference.
At each evaluation step, the policy predicts 32 actions, executes the first 16,
and replans from new observations.
Task success rate is measured as the percentage of completed episodes across
five seeds with 50 episodes per task,
resulting in 500 episodes for LIBERO, 200 for MetaWorld,
and 150 each for RoboMimic and MimicGen.
We average task success rates within each benchmark and report the mean $\pm$ standard error across seeds.

\paragraph{Training Configuration.}
Following OAT~\cite{oat}, we split complete trajectories in each dataset into
90\% for training and 10\% for validation.
We pretrain one ROAT tokenizer per dataset and keep it frozen during policy learning.
We optimize the policy and observation encoder with AdamW using learning rates
of $5 \times 10^{-5}$ and $10^{-5}$,
respectively, and use exponential moving average weights for evaluation.

\subsection{Closed-Loop Performance}
\label{sec:performance}
As shown in Table~\ref{tab:simulation},
we evaluate closed-loop task success across four simulation benchmarks by training a single ROAT policy per benchmark and decoding $k \in \{1, 2, 4, 8\}$ predicted token pairs at inference.
Among the baselines, unordered tokenizers including Bin, FAST,
and QueST generally lag behind ordered methods and rely on decoding the full sequence.
OAT enables flexible prefix decoding as $k$ increases,
yet its performance remains constrained by single-code quantization.
In contrast,
ROAT achieves higher mean closed-loop success rates than OAT at every matched
latent position count across all four benchmarks,
with ROAT-8 attaining the highest overall performance.

This improvement follows directly from resolving the single-code bottleneck while preserving ordered prefix decoding.
Affine Residual Quantization recovers fine action details discarded by the base code without expanding the vocabulary.
Interleaved Pair Modeling keeps each token pair intact during prefix decoding and allows later base predictions to condition on earlier residual corrections.
As a result,
the autoregressive policy predicts residual tokens reliably at test time,
and the decoder translates these refined latents into more accurate continuous trajectories for closed-loop execution.

\subsection{Analysis Experiments}
\label{sec:analysis_experiments}
\begin{figure}[!t]
\centering
\begingroup
\definecolor{oatblue}{HTML}{8FC9FF}
\definecolor{roatcoral}{HTML}{F19C99}
\pgfplotsset{oat/.style={oatblue, mark=*, mark size=1.7pt, line width=0.85pt}, roat/.style={roatcoral, densely dashed, mark=square*, mark size=1.7pt, mark options={solid}, line width=0.85pt}}
\begin{tikzpicture}
\begin{groupplot}[
    group style={group name=benchmarks, group size=2 by 2, horizontal sep=0.61cm, vertical sep=0.70cm,
        yticklabels at=edge left, xticklabels at=edge bottom},
    scale only axis, width=3.30cm, height=2.23cm,
    xmode=log, log basis x=2, xmin=0.88, xmax=9.1, xtick={1,2,4,8}, xticklabels={1,2,4,8},
    ymode=log, ymin=0.001, ymax=0.05, ytick={0.001,0.003,0.01,0.03}, yticklabels={0.001,0.003,0.01,0.03},
    axis lines=left, tick align=outside, minor tick num=0,
    ymajorgrids, grid style={gray!23},
    tick label style={font=\scisfigurefont}, title style={font=\scisfigurefont\bfseries}, label style={font=\scisfigurefont},
]
\nextgroupplot[title={LIBERO},
    legend to name=arxiv-reconstruction-legend,
    legend style={legend columns=2, draw=none, fill=none,
        font=\scisfigurefont, inner sep=0pt, /tikz/every even column/.append style={column sep=1em}}]
\addplot[oat] coordinates {(1,0.0159) (2,0.0070) (4,0.0039) (8,0.0021)};
\addlegendentry{OAT}
\addplot[roat] coordinates {(1,0.0072) (2,0.0043) (4,0.0025) (8,0.0012)};
\addlegendentry{ROAT}
\nextgroupplot[title={RoboMimic}]
\addplot[oat] coordinates {(1,0.0179) (2,0.0100) (4,0.0063) (8,0.0044)};
\addplot[roat] coordinates {(1,0.0114) (2,0.0080) (4,0.0054) (8,0.0033)};
\nextgroupplot[title={MetaWorld}]
\addplot[oat] coordinates {(1,0.0401) (2,0.0063) (4,0.0042) (8,0.0033)};
\addplot[roat] coordinates {(1,0.0076) (2,0.0037) (4,0.0032) (8,0.0026)};
\nextgroupplot[title={MimicGen}]
\addplot[oat] coordinates {(1,0.0236) (2,0.0092) (4,0.0062) (8,0.0047)};
\addplot[roat] coordinates {(1,0.0098) (2,0.0061) (4,0.0048) (8,0.0038)};
\end{groupplot}
\node[rotate=90, anchor=south, font=\scisfigurefont]
    at ($(benchmarks c1r1.north west)!0.5!(benchmarks c1r2.south west)+(-30pt,0)$) {Reconstruction MSE $\downarrow$};
\node[anchor=north, font=\scisfigurefont, yshift=-15pt] at ($(benchmarks c1r2.south west)!0.5!(benchmarks c2r2.south east)$) {Latent positions $k$};
\node[anchor=south, inner sep=0pt, yshift=4pt] at (current bounding box.north)
    {\pgfplotslegendfromname{arxiv-reconstruction-legend}};
\end{tikzpicture}
\endgroup\par
\captionsetup{aboveskip=2pt}
\caption{\textbf{Action reconstruction MSE at matched latent position counts.}
All panels share the same logarithmic vertical scale.
ROAT achieves lower reconstruction error than OAT at every evaluated $k \in \{1, 2, 4, 8\}$ across all four benchmarks.}
\label{fig:reconstruction}
\end{figure}
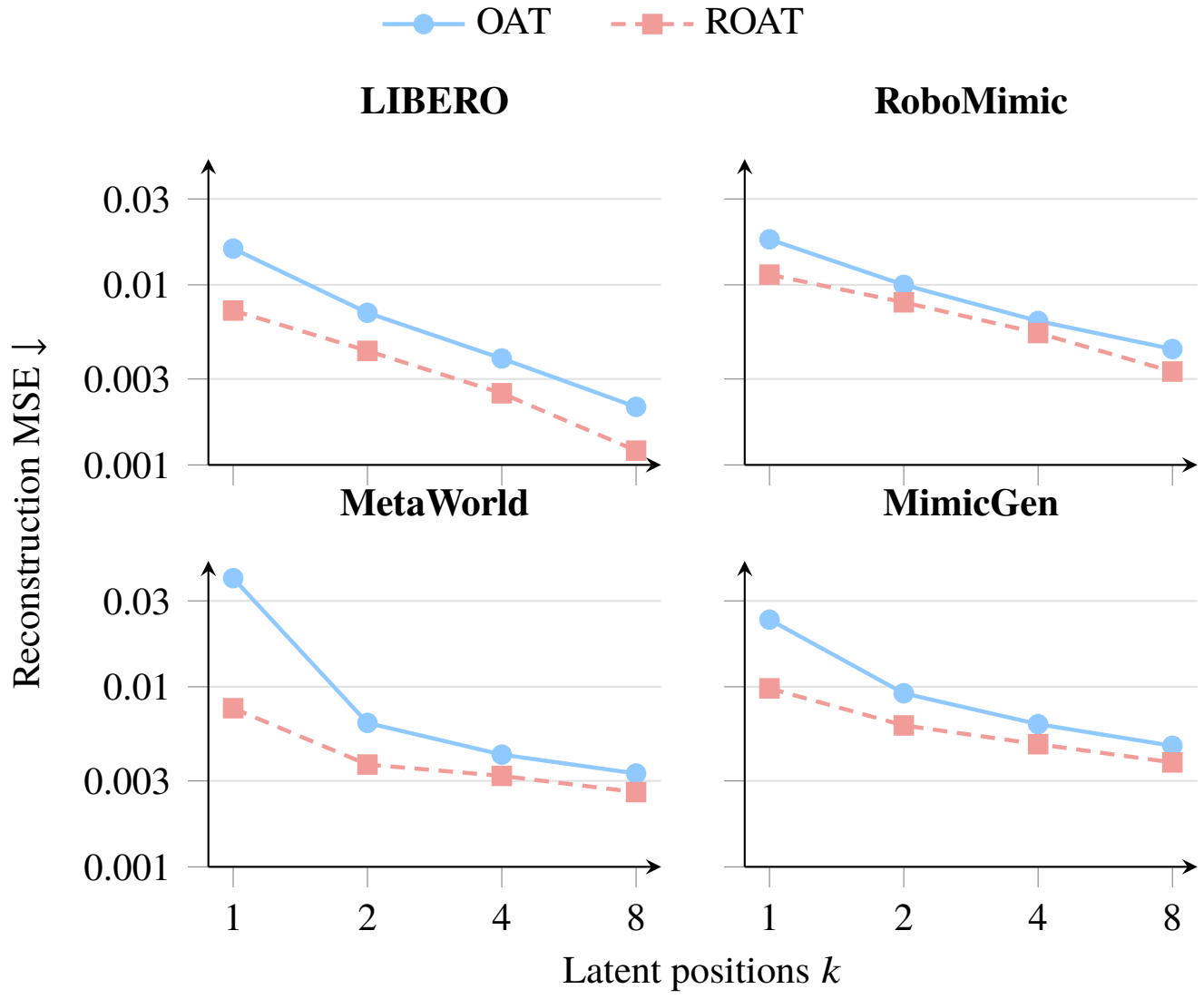

\subsubsection{Action Reconstruction}
\label{sec:reconstruction}
To assess how accurately each tokenizer represents continuous actions,
we compare the reconstruction MSE of OAT and ROAT at matched latent position counts in Figure~\ref{fig:reconstruction}.
OAT reduces reconstruction error as more latent positions are decoded,
reflecting the progressive nature of ordered prefixes.
However, encoding each position with a single FSQ code still leaves noticeable
quantization error even at $k=8$.
Compared with OAT,
ROAT achieves lower reconstruction MSE at every evaluated position count $k \in \{1, 2, 4, 8\}$ across all four benchmarks.
This improvement occurs because Affine Residual Quantization captures the unencoded error of the base stage over the shared grid.
By aligning narrow residuals with the discrete levels through a learnable affine
transformation,
the second stage avoids code collapse and expands the representational capacity.
These lower reconstruction errors provide a more faithful discrete action
interface,
directly supporting the closed-loop gains observed in Section~\ref{sec:performance}.

\begin{table*}[t]
\centering\footnotesize
\caption{\textbf{Closed-loop success and tokenizer reconstruction cost.}
$K$ denotes latent positions, and $N$ denotes generated tokens.
(a) At $N = 16$,
ROAT-8 outperforms OAT-16 in closed-loop success across all four benchmarks.
Bold marks the highest mean.
(b) Reconstruction GFLOPs cover encoding and decoding one action chunk of 32 steps without autoregressive generation.
The 7D group covers LIBERO, RoboMimic, and MimicGen.
The 4D group covers MetaWorld.
ROAT-8 requires fewer reconstruction GFLOPs than OAT-16.}
\label{tab:token_budget}
\captionsetup{skip=3pt}
\setlength{\tabcolsep}{6pt}
\begin{tabular*}{0.90\linewidth}{@{\extracolsep{\fill}}lrrrrrr@{}}
\toprule
\multicolumn{7}{@{}l}{\textit{(a) Closed-loop success rates (\%) $\uparrow$}}\\
Method & $K$ & $N$ & LIBERO & RoboMimic & MetaWorld & MimicGen\\
\midrule
OAT-8 & 8 & 8 & \dearsuccess{55.2}{0.5} & \dearsuccess{64.4}{1.8} & \dearsuccess{39.7}{1.7} & \dearsuccess{31.9}{1.2}\\
OAT-16 & 16 & 16 & \dearsuccess{57.0}{0.8} & \dearsuccess{69.5}{0.9} & \dearsuccess{36.8}{1.4} & \dearsuccess{41.5}{1.4}\\
ROAT-8 & 8 & 16 & \dearsuccess{\mathbf{65.0}}{0.3} & \dearsuccess{\mathbf{70.4}}{0.7} & \dearsuccess{\mathbf{43.7}}{1.1} & \dearsuccess{\mathbf{50.1}}{1.4}\\
\midrule
\multicolumn{3}{@{}l}{\textit{(b) Tokenizer reconstruction budgets}} & \multicolumn{2}{c}{7D actions} & \multicolumn{2}{c}{4D actions}\\
\cmidrule(lr){4-5}\cmidrule(lr){6-7}
Method & $K$ & $N$ & Params. (M) & GFLOPs $\downarrow$ & Params. (M) & GFLOPs $\downarrow$\\
\midrule
OAT-8 & 8 & 8 & 5.812 & 0.3778 & 5.811 & 0.3777\\
OAT-16 & 16 & 16 & 5.817 & 0.4139 & 5.815 & 0.4138\\
ROAT-8 & 8 & 16 & 5.812 & 0.3778 & 5.811 & 0.3777\\
\bottomrule
\end{tabular*}
\end{table*}

\begin{table}[t]
\centering\footnotesize
\captionsetup{font=footnotesize}
\caption{\textbf{Effect of the number of quantization stages on LIBERO-10.}
$K$ denotes latent positions, and $N$ denotes generated tokens.
Two stages substantially lower reconstruction MSE and improve task success over one stage.
Adding a third stage increases the token budget to 24 with only marginal gains.}
\label{tab:stage_count}
\setlength{\tabcolsep}{3pt}
\renewcommand{\arraystretch}{1.0}
\begin{tabular*}{\linewidth}{@{\extracolsep{\fill}}lccrr@{}}
\toprule
Quantization stages & $K$ & $N$ &  MSE $\downarrow$ & Success (\%) $\uparrow$\\
\midrule
1-stage (OAT-8) & 8 & 8 & 0.00209 & \dearsuccess{55.2}{0.5}\\
2-stage (ROAT-8) & 8 & 16 & 0.00118 & \dearsuccess{65.0}{0.3}\\
3-stage & 8 & 24 & 0.00112 & \dearsuccess{66.2}{1.3}\\
\bottomrule
\end{tabular*}
\end{table}

\begin{table*}[!t]
\centering\footnotesize
\caption{\textbf{Effect of Affine Residual Quantization on four simulation benchmarks.}
Both variants use eight latent positions.
MSE measures action reconstruction error.
SR denotes closed-loop success rate, reported as mean $\pm$ standard error.
Bold marks the better result for each benchmark and metric.}
\label{tab:affine_ablation}
\setlength{\tabcolsep}{4pt}
\renewcommand{\arraystretch}{1.12}
\begin{tabular*}{\textwidth}{@{\extracolsep{\fill}}lrrrrrrrr@{}}
\toprule
Method & \multicolumn{2}{c}{LIBERO} & \multicolumn{2}{c}{RoboMimic} & \multicolumn{2}{c}{MetaWorld} & \multicolumn{2}{c}{MimicGen} \\
\cmidrule(lr){2-3}\cmidrule(lr){4-5}\cmidrule(lr){6-7}\cmidrule(lr){8-9}
 & MSE $\downarrow$ & SR (\%) $\uparrow$ & MSE $\downarrow$ & SR (\%) $\uparrow$ & MSE $\downarrow$ & SR (\%) $\uparrow$ & MSE $\downarrow$ & SR (\%) $\uparrow$ \\
\midrule
ROAT-8 (full) & \textbf{0.0012} & \dearsuccess{\mathbf{65.0}}{0.3} & \textbf{0.0033} & \dearsuccess{\mathbf{70.4}}{0.7} & \textbf{0.0026} & \dearsuccess{\mathbf{43.7}}{1.1} & \textbf{0.0038} & \dearsuccess{\mathbf{50.1}}{1.4} \\
w/o affine calibration & 0.0019 & \dearsuccess{56.1}{0.8} & 0.0046 & \dearsuccess{66.5}{0.5} & 0.0032 & \dearsuccess{40.3}{0.5} & 0.0045 & \dearsuccess{33.1}{0.8} \\
\bottomrule
\end{tabular*}
\par\vspace{8pt}
\begin{minipage}{\textwidth}
\centering
\begin{minipage}{0.94\textwidth}
\begingroup
\setlength{\unitlength}{\dimexpr\linewidth/1377\relax}%
\begin{overpic}[width=\linewidth,abs,unit=\unitlength]{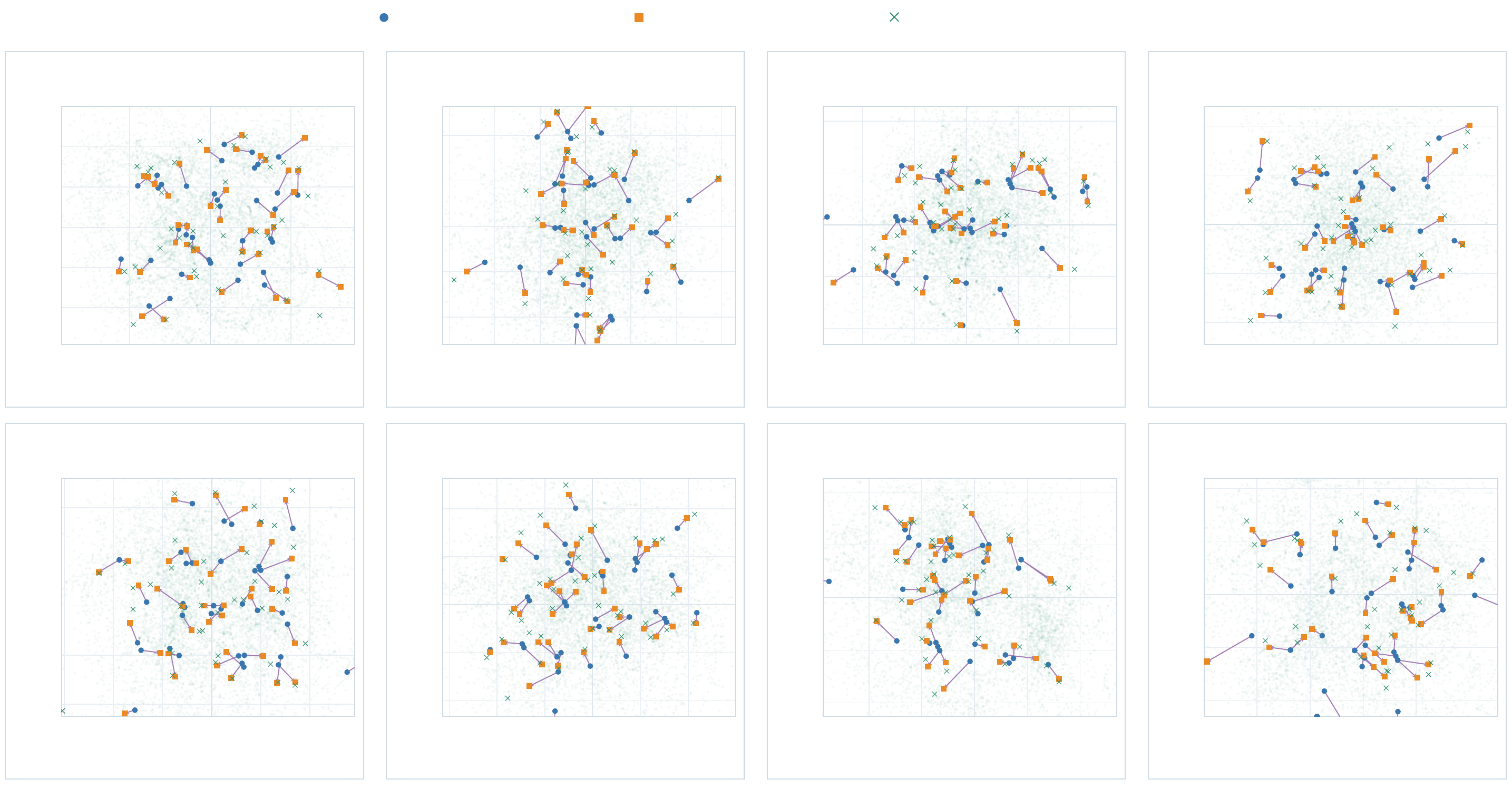}%
  \scisfiglabel[l]{363.7200}{701.0000}{8}{\color[HTML]{173047}\textbf{Base $\mathbf{u}_i$}}%
  \scisfiglabel[l]{596.0800}{701.0000}{8}{\color[HTML]{173047}\textbf{Refined $\hat{\mathbf{b}}_i$}}%
  \scisfiglabel[l]{829.0800}{701.0000}{8}{\color[HTML]{173047}\textbf{Target $\mathbf{b}_i$}}%
  \scisfiglabel[r]{323.0000}{640.5000}{8}{\color[HTML]{173047}\textbf{Position 1}}%
  \scisfiglabel{118.1658}{386.5000}{8}{\color[HTML]{4F6478}\textminus{}1}%
  \scisfiglabel{191.5126}{386.5000}{8}{\color[HTML]{4F6478}0}%
  \scisfiglabel{264.8593}{386.5000}{8}{\color[HTML]{4F6478}1}%
  \scisfiglabel[r]{50.0000}{438.5567}{8}{\color[HTML]{4F6478}\textminus{}1}%
  \scisfiglabel[r]{50.0000}{475.2454}{8}{\color[HTML]{4F6478}\textminus{}0.5}%
  \scisfiglabel[r]{50.0000}{511.9340}{8}{\color[HTML]{4F6478}0}%
  \scisfiglabel[r]{50.0000}{548.6227}{8}{\color[HTML]{4F6478}0.5}%
  \scisfiglabel[r]{50.0000}{585.3113}{8}{\color[HTML]{4F6478}1}%
  \scisfiglabel[r]{50.0000}{622.0000}{8}{\color[HTML]{4F6478}1.5}%
  \scisfiglabel{189.5000}{364.5000}{8}{\color[HTML]{4F6478}\textbf{PC1}}%
  \scisfiglabel[l]{21.0000}{640.5000}{8}{\color[HTML]{4F6478}\textbf{PC2}}%
  \scisfiglabel[r]{670.0000}{640.5000}{8}{\color[HTML]{173047}\textbf{Position 2}}%
  \scisfiglabel{409.1655}{386.5000}{8}{\color[HTML]{4F6478}\textminus{}1.5}%
  \scisfiglabel{450.5348}{386.5000}{8}{\color[HTML]{4F6478}\textminus{}1}%
  \scisfiglabel{491.9042}{386.5000}{8}{\color[HTML]{4F6478}\textminus{}0.5}%
  \scisfiglabel{533.2735}{386.5000}{8}{\color[HTML]{4F6478}0}%
  \scisfiglabel{574.6429}{386.5000}{8}{\color[HTML]{4F6478}0.5}%
  \scisfiglabel{616.0122}{386.5000}{8}{\color[HTML]{4F6478}1}%
  \scisfiglabel{657.3816}{386.5000}{8}{\color[HTML]{4F6478}1.5}%
  \scisfiglabel[r]{397.0000}{429.9662}{8}{\color[HTML]{4F6478}\textminus{}1}%
  \scisfiglabel[r]{397.0000}{471.3528}{8}{\color[HTML]{4F6478}\textminus{}0.5}%
  \scisfiglabel[r]{397.0000}{512.7394}{8}{\color[HTML]{4F6478}0}%
  \scisfiglabel[r]{397.0000}{554.1260}{8}{\color[HTML]{4F6478}0.5}%
  \scisfiglabel[r]{397.0000}{595.5126}{8}{\color[HTML]{4F6478}1}%
  \scisfiglabel{536.5000}{364.5000}{8}{\color[HTML]{4F6478}\textbf{PC1}}%
  \scisfiglabel[l]{368.0000}{640.5000}{8}{\color[HTML]{4F6478}\textbf{PC2}}%
  \scisfiglabel[r]{1017.0000}{640.5000}{8}{\color[HTML]{173047}\textbf{Position 3}}%
  \scisfiglabel{785.8389}{386.5000}{8}{\color[HTML]{4F6478}\textminus{}1}%
  \scisfiglabel{833.0119}{386.5000}{8}{\color[HTML]{4F6478}\textminus{}0.5}%
  \scisfiglabel{880.1849}{386.5000}{8}{\color[HTML]{4F6478}0}%
  \scisfiglabel{927.3579}{386.5000}{8}{\color[HTML]{4F6478}0.5}%
  \scisfiglabel{974.5309}{386.5000}{8}{\color[HTML]{4F6478}1}%
  \scisfiglabel[r]{744.0000}{419.6755}{8}{\color[HTML]{4F6478}\textminus{}1}%
  \scisfiglabel[r]{744.0000}{466.8786}{8}{\color[HTML]{4F6478}\textminus{}0.5}%
  \scisfiglabel[r]{744.0000}{514.0816}{8}{\color[HTML]{4F6478}0}%
  \scisfiglabel[r]{744.0000}{561.2847}{8}{\color[HTML]{4F6478}0.5}%
  \scisfiglabel[r]{744.0000}{608.4878}{8}{\color[HTML]{4F6478}1}%
  \scisfiglabel{883.5000}{364.5000}{8}{\color[HTML]{4F6478}\textbf{PC1}}%
  \scisfiglabel[l]{715.0000}{640.5000}{8}{\color[HTML]{4F6478}\textbf{PC2}}%
  \scisfiglabel[r]{1364.0000}{640.5000}{8}{\color[HTML]{173047}\textbf{Position 4}}%
  \scisfiglabel{1140.1689}{386.5000}{8}{\color[HTML]{4F6478}\textminus{}1}%
  \scisfiglabel{1184.8287}{386.5000}{8}{\color[HTML]{4F6478}\textminus{}0.5}%
  \scisfiglabel{1229.4884}{386.5000}{8}{\color[HTML]{4F6478}0}%
  \scisfiglabel{1274.1481}{386.5000}{8}{\color[HTML]{4F6478}0.5}%
  \scisfiglabel{1318.8078}{386.5000}{8}{\color[HTML]{4F6478}1}%
  \scisfiglabel[r]{1371.4676}{386.5000}{8}{\color[HTML]{4F6478}1.5}%
  \scisfiglabel[r]{1091.0000}{425.1340}{8}{\color[HTML]{4F6478}\textminus{}1}%
  \scisfiglabel[r]{1091.0000}{469.8763}{8}{\color[HTML]{4F6478}\textminus{}0.5}%
  \scisfiglabel[r]{1091.0000}{514.6186}{8}{\color[HTML]{4F6478}0}%
  \scisfiglabel[r]{1091.0000}{559.3608}{8}{\color[HTML]{4F6478}0.5}%
  \scisfiglabel[r]{1091.0000}{604.1031}{8}{\color[HTML]{4F6478}1}%
  \scisfiglabel{1230.5000}{364.5000}{8}{\color[HTML]{4F6478}\textbf{PC1}}%
  \scisfiglabel[l]{1062.0000}{640.5000}{8}{\color[HTML]{4F6478}\textbf{PC2}}%
  \scisfiglabel[r]{323.0000}{301.5000}{8}{\color[HTML]{173047}\textbf{Position 5}}%
  \scisfiglabel{58.6834}{47.5000}{8}{\color[HTML]{4F6478}\textminus{}1.5}%
  \scisfiglabel{103.4070}{47.5000}{8}{\color[HTML]{4F6478}\textminus{}1}%
  \scisfiglabel{148.1307}{47.5000}{8}{\color[HTML]{4F6478}\textminus{}0.5}%
  \scisfiglabel{192.8543}{47.5000}{8}{\color[HTML]{4F6478}0}%
  \scisfiglabel{237.5779}{47.5000}{8}{\color[HTML]{4F6478}0.5}%
  \scisfiglabel{282.3015}{47.5000}{8}{\color[HTML]{4F6478}1}%
  \scisfiglabel[r]{50.0000}{77.1856}{8}{\color[HTML]{4F6478}\textminus{}1}%
  \scisfiglabel[r]{50.0000}{121.9278}{8}{\color[HTML]{4F6478}\textminus{}0.5}%
  \scisfiglabel[r]{50.0000}{166.6701}{8}{\color[HTML]{4F6478}0}%
  \scisfiglabel[r]{50.0000}{211.4124}{8}{\color[HTML]{4F6478}0.5}%
  \scisfiglabel[r]{50.0000}{256.1546}{8}{\color[HTML]{4F6478}1}%
  \scisfiglabel{189.5000}{25.5000}{8}{\color[HTML]{4F6478}\textbf{PC1}}%
  \scisfiglabel[l]{21.0000}{301.5000}{8}{\color[HTML]{4F6478}\textbf{PC2}}%
  \scisfiglabel[r]{670.0000}{301.5000}{8}{\color[HTML]{173047}\textbf{Position 6}}%
  \scisfiglabel{409.2187}{47.5000}{8}{\color[HTML]{4F6478}\textminus{}1.5}%
  \scisfiglabel{452.7667}{47.5000}{8}{\color[HTML]{4F6478}\textminus{}1}%
  \scisfiglabel{496.3148}{47.5000}{8}{\color[HTML]{4F6478}\textminus{}0.5}%
  \scisfiglabel{539.8628}{47.5000}{8}{\color[HTML]{4F6478}0}%
  \scisfiglabel{583.4108}{47.5000}{8}{\color[HTML]{4F6478}0.5}%
  \scisfiglabel{626.9588}{47.5000}{8}{\color[HTML]{4F6478}1}%
  \scisfiglabel[r]{397.0000}{80.8544}{8}{\color[HTML]{4F6478}\textminus{}1}%
  \scisfiglabel[r]{397.0000}{124.4781}{8}{\color[HTML]{4F6478}\textminus{}0.5}%
  \scisfiglabel[r]{397.0000}{168.1019}{8}{\color[HTML]{4F6478}0}%
  \scisfiglabel[r]{397.0000}{211.7256}{8}{\color[HTML]{4F6478}0.5}%
  \scisfiglabel[r]{397.0000}{255.3493}{8}{\color[HTML]{4F6478}1}%
  \scisfiglabel{536.5000}{25.5000}{8}{\color[HTML]{4F6478}\textbf{PC1}}%
  \scisfiglabel[l]{368.0000}{301.5000}{8}{\color[HTML]{4F6478}\textbf{PC2}}%
  \scisfiglabel[r]{1017.0000}{301.5000}{8}{\color[HTML]{173047}\textbf{Position 7}}%
  \scisfiglabel{791.5732}{47.5000}{8}{\color[HTML]{4F6478}\textminus{}1}%
  \scisfiglabel{839.6421}{47.5000}{8}{\color[HTML]{4F6478}\textminus{}0.5}%
  \scisfiglabel{887.7111}{47.5000}{8}{\color[HTML]{4F6478}0}%
  \scisfiglabel{935.7800}{47.5000}{8}{\color[HTML]{4F6478}0.5}%
  \scisfiglabel{983.8490}{47.5000}{8}{\color[HTML]{4F6478}1}%
  \scisfiglabel[r]{744.0000}{78.4384}{8}{\color[HTML]{4F6478}\textminus{}1}%
  \scisfiglabel[r]{744.0000}{126.4468}{8}{\color[HTML]{4F6478}\textminus{}0.5}%
  \scisfiglabel[r]{744.0000}{174.4553}{8}{\color[HTML]{4F6478}0}%
  \scisfiglabel[r]{744.0000}{222.4637}{8}{\color[HTML]{4F6478}0.5}%
  \scisfiglabel[r]{744.0000}{270.4722}{8}{\color[HTML]{4F6478}1}%
  \scisfiglabel{883.5000}{25.5000}{8}{\color[HTML]{4F6478}\textbf{PC1}}%
  \scisfiglabel[l]{715.0000}{301.5000}{8}{\color[HTML]{4F6478}\textbf{PC2}}%
  \scisfiglabel[r]{1364.0000}{301.5000}{8}{\color[HTML]{173047}\textbf{Position 8}}%
  \scisfiglabel{1144.8543}{47.5000}{8}{\color[HTML]{4F6478}\textminus{}1}%
  \scisfiglabel{1193.1558}{47.5000}{8}{\color[HTML]{4F6478}\textminus{}0.5}%
  \scisfiglabel{1241.4573}{47.5000}{8}{\color[HTML]{4F6478}0}%
  \scisfiglabel{1289.7588}{47.5000}{8}{\color[HTML]{4F6478}0.5}%
  \scisfiglabel{1338.0603}{47.5000}{8}{\color[HTML]{4F6478}1}%
  \scisfiglabel[r]{1091.0000}{80.7649}{8}{\color[HTML]{4F6478}\textminus{}1}%
  \scisfiglabel[r]{1091.0000}{129.0866}{8}{\color[HTML]{4F6478}\textminus{}0.5}%
  \scisfiglabel[r]{1091.0000}{177.4082}{8}{\color[HTML]{4F6478}0}%
  \scisfiglabel[r]{1091.0000}{225.7299}{8}{\color[HTML]{4F6478}0.5}%
  \scisfiglabel[r]{1091.0000}{274.0515}{8}{\color[HTML]{4F6478}1}%
  \scisfiglabel{1230.5000}{25.5000}{8}{\color[HTML]{4F6478}\textbf{PC1}}%
  \scisfiglabel[l]{1062.0000}{301.5000}{8}{\color[HTML]{4F6478}\textbf{PC2}}%
\end{overpic}%
\endgroup

\end{minipage}

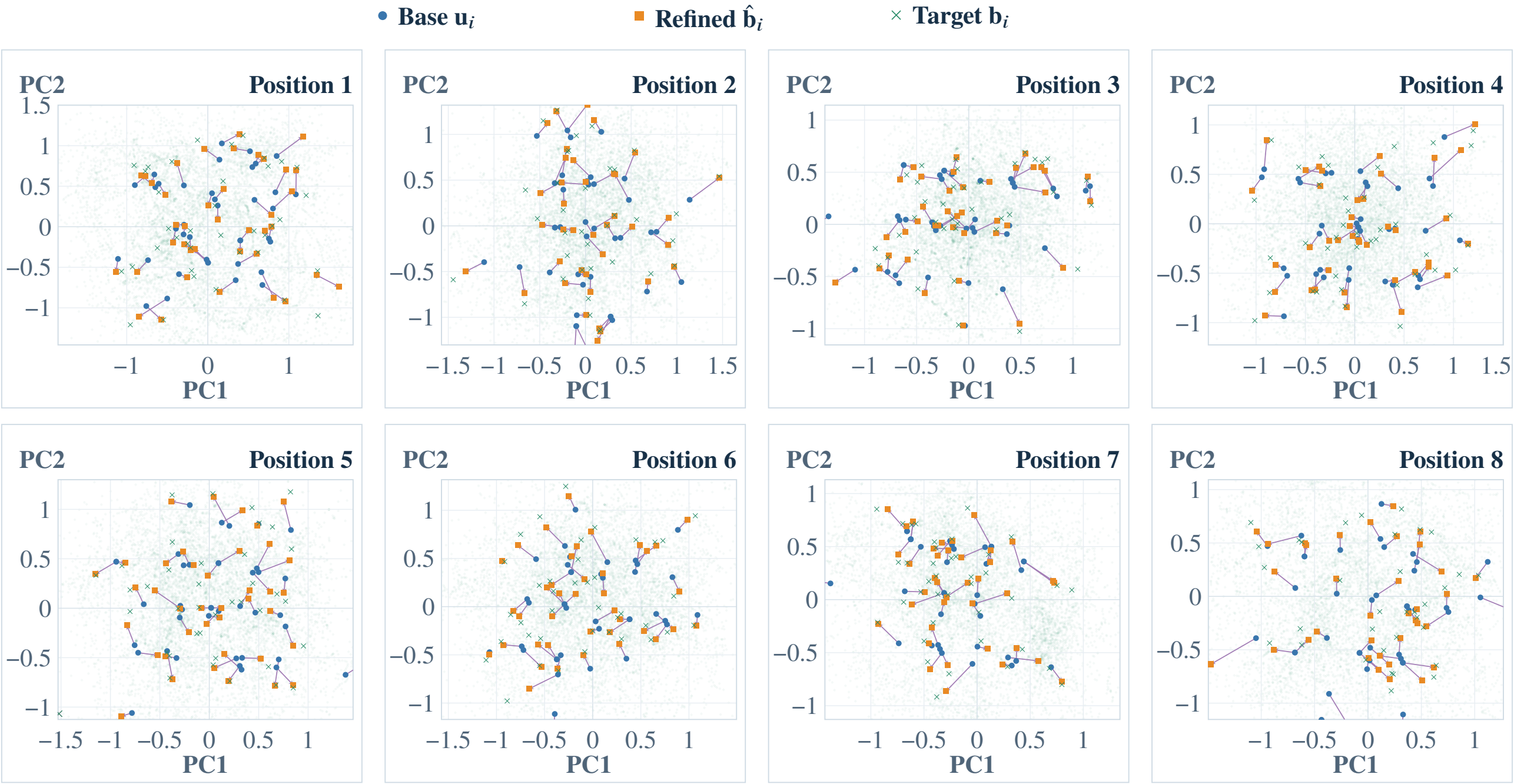
\captionof{figure}{\textbf{Residual refinement at eight latent positions on LIBERO.}
Each panel shows one latent position.
Blue circles denote base vectors $\mathbf{u}_i$,
orange squares denote refined vectors $\vbhat_i=\mathbf{u}_i+\mathbf{c}_i$,
and green crosses denote continuous encoder targets $\vb_i$.
Arrows point from the base vectors to the refined vectors.
All panels share the same PCA projection.
In the original latent space, residual refinement brings nearly all sampled
vectors closer to their encoder targets.}
\label{fig:register_refinement}
\end{minipage}
\end{table*}

\subsubsection{Comparison at a Matched Token Budget and Reconstruction Cost}
\label{sec:budget}
To evaluate the trade-off between latent position count and per-position
precision under matched token budgets,
we compare OAT and ROAT in Table~\ref{tab:simulation} and Table~\ref{tab:token_budget}.
Under a tight budget of eight tokens in Table~\ref{tab:simulation},
OAT-8 achieves higher mean success than ROAT-4 on LIBERO and MimicGen while trailing on RoboMimic and MetaWorld.
When the total token budget is small,
allocating enough latent positions to capture the coarse structure of a 32-step action chunk can be more critical than refining fewer positions.
Once sufficient positions are available at $K = 8$,
we compare OAT-16 and ROAT-8 at a matched budget of 16 tokens per action chunk in Table~\ref{tab:token_budget}.
Expanding OAT from 8 to 16 positions improves success on three benchmarks but
degrades performance on MetaWorld in Table~\ref{tab:token_budget}(a),
while increasing tokenizer reconstruction compute in Table~\ref{tab:token_budget}(b).
Under the same 16-token budget,
ROAT-8 outperforms OAT-16 in mean closed-loop success rate on all four benchmarks while keeping parameter counts and reconstruction GFLOPs comparable to OAT-8.
This advantage stems from how the extra eight tokens are used.
Once eight positions capture the main trajectory structure,
adding more single-code positions in OAT-16 offers limited accuracy gains and lengthens the latent sequence processed by the encoder and decoder.
In contrast, Affine Residual Quantization uses those eight tokens to refine the
existing eight positions,
directly reducing quantization error without lengthening the latent sequence.
Although both methods require 16 autoregressive policy steps,
decoding eight refined latents instead of sixteen lowers tokenizer
reconstruction GFLOPs,
while the learnable affine calibration adds negligible parameter and computational overhead.

\subsubsection{Effect of the Number of Quantization Stages}
\label{sec:stage_count}
To examine how the number of quantization stages affects reconstruction accuracy
and task success, we compare one, two,
and three stages on LIBERO-10 at a fixed $K = 8$ in Table~\ref{tab:stage_count}.
The single-stage OAT-8 baseline leaves a relatively high reconstruction MSE of 0.00209 and reaches 55.2\% closed-loop success.
Extending to three stages increases the token budget by 50\% to 24 tokens,
yet it reduces MSE only marginally to 0.00112 and adds a small success gain relative to the standard error.
In contrast,
the two-stage ROAT-8 configuration lowers MSE to 0.00118 and raises closed-loop success to 65.0\% using 16 tokens.
Under Affine Residual Quantization,
the first residual stage already captures the dominant quantization error left
by the base code,
driving most of the fidelity gain.
Once these primary offsets are corrected,
the remaining residuals carry much smaller variations that yield diminishing returns for action reconstruction.
At the same time,
adding a third stage lengthens the autoregressive sequence and increases
prediction difficulty for the policy,
offsetting the minor representational gain.
Two stages therefore offer the best balance between token budget and closed-loop performance.

\subsection{Ablation Studies}
\label{sec:ablations}

\subsubsection{Affine Residual Quantization}
\label{sec:affine_ablation}
To evaluate the impact of affine calibration in Affine Residual Quantization,
we compare full ROAT against an uncalibrated variant with
$\mathbf{S} = \mathbf{I}_{d_b}$ and $\mathbf{t} = \mathbf{0}$ at $K = 8$ latent
positions,
where $\mathbf{I}_{d_b}$ is the identity matrix.
Under this setting, the second FSQ stage quantizes raw residuals directly,
and both variants pretrain separate frozen tokenizers before training policies
under identical data, FSQ levels,
action horizons, and training budgets.
As shown in Tables~\ref{tab:simulation} and~\ref{tab:affine_ablation},
removing affine calibration drops closed-loop success rates close to those of
OAT-8 across all four benchmarks,
whereas full ROAT consistently achieves higher performance.
Because raw residuals span a much narrower dynamic range than base latents,
quantizing them directly over the shared FSQ grid causes most values to collapse onto a few central levels.
This code collapse wastes discrete capacity and largely neutralizes the second stage.
By rescaling and centering the residuals to match the shared grid,
learnable affine calibration restores effective utilization of the discrete levels and translates residual refinement into consistent closed-loop gains.

\begin{table}[!t]
\centering\footnotesize
\caption{\textbf{Effect of Interleaved Pair Modeling on LIBERO-10.}
$K$ is the number of latent positions and $N$ is the number of generated tokens.
Both variants use the same frozen tokenizer and therefore have the same reconstruction MSE.
Closed-loop success rates are reported as means $\pm$ standard error.}
\label{tab:token_order_ablation}
\setlength{\tabcolsep}{3pt}
\renewcommand{\arraystretch}{1.10}
\begin{tabular*}{\linewidth}{@{\extracolsep{\fill}}lccrr@{}}
\toprule
Generation order & $K$ & $N$ &  MSE $\downarrow$ & Success (\%) $\uparrow$\\
\midrule
Interleaved (ROAT-8) & 8 & 16 & 0.00118 & \dearsuccess{65.0}{0.3}\\
Stagewise & 8 & 16 & 0.00118 & \dearsuccess{57.8}{0.7}\\
\bottomrule
\end{tabular*}
\end{table}

\subsubsection{Interleaved Pair Modeling}
\label{sec:token_order_ablation}
To evaluate the impact of token ordering in Interleaved Pair Modeling,
we compare interleaved and stagewise generation on LIBERO-10.
Interleaved generation predicts each residual token immediately after its
corresponding base token,
whereas stagewise generation predicts all base tokens before any residual tokens.
We train a separate policy for each order under identical data, architecture,
optimization settings,
and training budgets while keeping the pretrained tokenizer frozen.
As shown in Table~\ref{tab:token_order_ablation},
stagewise generation trails interleaved generation by 7.2 percentage points in closed-loop success under the same token budget.
This gap stems from how an autoregressive policy conditions each step on previously generated tokens.
Under stagewise generation, each base token relies solely on previous base
tokens before any residual refinement occurs.
Earlier refinements therefore cannot guide later positions.
This limits the accuracy of later base predictions.
Under Interleaved Pair Modeling,
placing each residual token immediately after its base token exposes the refined
latent representation to all subsequent steps,
allowing later base predictions to condition directly on earlier corrections.

\begin{figure*}[!t]
\centering
\begin{minipage}{0.94\textwidth}
\input{figures/policy_action_coordinate_case_labels}
\end{minipage}
\caption{\textbf{Effect of residual refinement on decoded XYZ commands on LIBERO.}
Top: average commanded XYZ displacement per step in world coordinates (mm).
Bottom: mean squared errors relative to the corresponding demonstration commands (mm$^2$).
The horizontal axis shows the first 16 steps within each predicted action chunk.
Shaded bands show 95\% confidence intervals at each step.
Adding the residuals predicted by the policy brings the decoded XYZ commands closer to the demonstration commands.}
\label{fig:policy_action_case}
\par\vspace{8pt}
\centering
\begin{minipage}{0.90\linewidth}
\input{figures/real_robot_layout_labels}
\end{minipage}
\caption{\textbf{Real-world robot setup and tasks.}
\textbf{Top:} Three camera views (left to right: front, side, and wrist).
\textbf{Middle:} Cube stacking.
From left to right, the frames show the initial block positions, the grasp,
alignment above the second block, and the completed stack.
\textbf{Bottom:} Pen placement.
From left to right, the frames show the pen on the table, the grasp,
insertion into the holder, and release.}
\label{fig:real_robot}
\end{figure*}

\subsection{Simulation Analysis and Real-World Evaluation}
\label{sec:simulation_real_analysis}
\subsubsection{Residual Refinement in Latent Space}
\label{sec:register_refinement}
As shown in Figure~\ref{fig:register_refinement},
residual refinement moves quantized latent vectors much closer to their continuous encoder targets.
To obtain this comparison,
we encode demonstration action chunks with a tokenizer pretrained on LIBERO and project all eight latent positions into a shared 2D space using a single PCA fit on the encoder targets.
We further measure errors in the original 4D latent space across all eight positions over 8,192 validation windows from 50 demonstration trajectories.
Adding the residual stage reduces MSE relative to encoder targets by 78.8\% and moves 99.84\% of sampled vectors closer to their targets.
The base stage restricts latents to a coarse discrete grid.
As a result,
base vectors still leave large errors relative to the continuous targets.
The second stage applies fine corrections around each base grid point to reduce these errors.
Moreover, the 99.84\% improvement rate shows a systematic gain across almost the
entire latent distribution.
The reduction does not come from only a few samples.
This correction confirms effective utilization of the residual codebook under affine calibration.

\subsubsection{Effect of Residual Refinement on Decoded Actions}
\label{sec:action_correction}
As illustrated in Figure~\ref{fig:policy_action_case},
residuals predicted by the policy also improve decoded XYZ translation commands in the world frame.
To verify this effect,
we decode the same ROAT-8 policy outputs with and without residual refinement using the frozen decoder on the same LIBERO validation windows as in Section~\ref{sec:register_refinement}.
We then apply inverse normalization, controller clipping,
and scaling before comparing the resulting commands and errors against demonstration commands.
Including the predicted residuals reduces aggregate squared error across the three translation axes by 11.48\%.
Section~\ref{sec:register_refinement} evaluates residuals directly from the encoder.
In contrast, this experiment tests residuals predicted by the policy.
Poor predictions would add noise and worsen the decoded actions.
Instead,
the lower translation error shows that the policy predicts useful residuals.
The frozen decoder turns these latent corrections into more accurate physical commands.
This higher action accuracy directly supports better manipulation performance.

\begin{figure*}[t]
\centering
\input{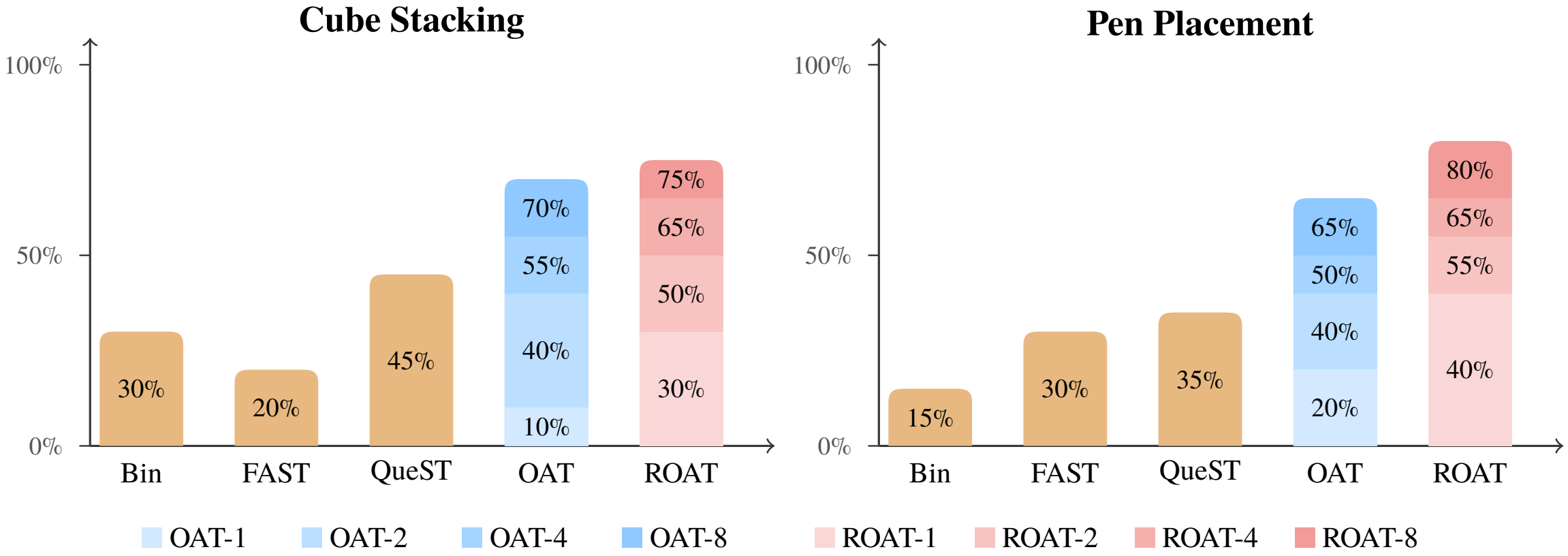}
\caption{\textbf{Real-world task success rates.}
Each percentage is measured over 20 trials per task and configuration.
The top of each colored layer marks the success rate for the corresponding configuration in the legend.
ROAT outperforms OAT at every matched latent position count on both tasks.}
\label{fig:real_success}
\end{figure*}

\subsubsection{Real-World Evaluation}
\label{sec:real}
As shown in Figure~\ref{fig:real_robot}, we evaluate Bin, FAST, QueST, OAT,
and ROAT on an SO-101 follower arm controlled via LeRobot to test whether simulation gains transfer to physical hardware.
The evaluation covers cube stacking and pen placement.
Visual observations consist of RGB images from front, side, and wrist cameras.
For each task, we collect 100 demonstrations by teleoperating the follower with
an SO-101 leader arm.
Each action specifies absolute target positions for the five arm joints and the gripper.
For OAT and ROAT,
we evaluate prefixes of $k \in \{1, 2, 4, 8\}$ latent positions.
We run 20 trials per task for each configuration.

As shown in Figure~\ref{fig:real_success},
ROAT achieves a higher success rate than OAT on both tasks at every matched latent position count.
ROAT also outperforms all unordered baselines on both tasks when using two or more latent positions.
Residual refinement retains its advantage even under physical camera noise and hardware dynamics.
These results confirm that the benefits of residual refinement in simulation extend to physical robot manipulation.

\FloatBarrier
\section{Conclusion}
\label{sec:conclusion}
In this paper,
we proposed Residual Ordered Action Tokenization (ROAT) to reduce quantization
error in ordered action tokenizers without expanding the vocabulary.
Specifically, ROAT introduced Affine Residual Quantization to pair each base code
with a calibrated residual code over the shared quantization grid,
and employed Interleaved Pair Modeling with prefix masking over complete
positions to preserve anytime decoding.
Extensive experiments across four simulation benchmarks and two physical
manipulation tasks demonstrated that ROAT achieved lower reconstruction error
and higher task success than OAT.
Currently, ROAT applies a fixed two-stage residual structure uniformly across
all latent positions.
In future work, we will explore adaptive token allocation based on motion
complexity and richer coding schemes under limited token budgets.


\begingroup
\small
\bibliographystyle{scis_migration}
\AddToHookNext{cmd/bibitem/before}{%
  \setlength{\itemsep}{0.5pt}%
  \setlength{\parskip}{0pt}%
}
\AddToHookNext{shipout/after}{\AddToHookNext{shipout/after}{\balance}}
\bibliography{bib/refs}
\endgroup
\end{document}